\documentclass[10pt]{article}
\usepackage[preprint]{tmlr}

\usepackage{hyperref}
\usepackage{url}
\usepackage{amsmath}
\usepackage{booktabs}
\usepackage{graphicx}
\usepackage{xcolor}
\usepackage{multirow}
\usepackage{enumitem}
\usepackage{xspace}
\usepackage{array}
\usepackage{placeins}
\newcolumntype{L}[1]{>{\raggedright\arraybackslash}p{#1}}

\newcommand{\pp}{\,pp\xspace}
\newcommand{\ci}[2]{\,[#1,\,#2]}

\title{Does Multi-Agent Debate Beat Sampling?\\Correction, Dependence and Measurement Error}

\author{\name Yongsheng Lian \email y0lian05@louisville.edu \\
      \addr University of Louisville, Louisville, KY 40223, USA}

\def\month{MM}
\def\year{YYYY}
\def\openreview{\url{https://openreview.net/forum?id=XXXX}}

\begin{document}

\maketitle

\begin{abstract}
Multi-agent debate lets language models exchange and revise solutions, but studies disagree on whether it beats independent sampling. We re-run four published pipelines and conduct new controlled experiments with six open-weight models on four reasoning benchmarks. We compare debate with equal-call sampling and matched private revision, then decompose each effect into correction of individual answers, loss of voting benefit through convergence, a smaller final vote and scoring error. In our re-runs, evaluation details materially change the conclusions drawn from earlier debate studies. A validated answer-reading procedure removes an apparent Debate-or-Vote decline because the released parser misses answer formats that become more common across rounds, while fixing seed and chat-template errors turns an apparent DMAD gain into a 3.9-point loss. In our controlled experiments, debate beats equal-call sampling only for Qwen3.8 on MATH at a 4,096-token limit, by 3.1 points. It does not beat matched private revision. Doubling Qwen3.8's token limit reduces its debate advantage to 0.5 points. Qwen2.5 loses significantly on MATH, and no detectable gain appears on MMLU-Pro or SuperGPQA. The decomposition explains this mixed pattern: revision can improve individual answers, but interaction makes them more dependent and erodes the value of voting. One-step reviews show that weaker models often adopt correct answers from stronger peers, whereas Qwen3.8 resists wrong weaker peers. A bridge analysis developed after the main experiments finds that generic plurality adoption reproduces convergence in every setting and the full debate effect in five of eight; the main exception is Qwen3.8 on MATH, whose correction occurs largely without a correct peer. Useful debate therefore requires truth-sensitive peer evidence without premature agreement.
\end{abstract}

\section{Introduction}

In multi-agent debate (MAD), several language-model agents answer a question, read each other's answers and revise them over several rounds \citep{du2024debate}.\footnote{\textbf{AI-use disclosure.} The author conceived the questions and studies. AI tools (Claude, Anthropic; Codex, OpenAI) assisted with coding and manuscript revision. The author checked all claims and numbers and takes responsibility for the content.} Reported results disagree. Some studies find that debate improves accuracy \citep{du2024debate}; others find no reliable gain over voting, attribute most of the benefit to the vote itself, or find that debate can lower accuracy \citep{smit2024mad,choi2025debate,wynn2025talk,zhu2026dmad}; and recent work finds that debate beats voting only under specific conditions \citep{zhao2026whendebatehelps}.

These studies differ in three ways, and each suggests a question. First, each reads the agents' answers with its own parser, and if debate changes how agents write their answers, the parser's errors change with it. \textbf{(1) How much of a measured round-to-round accuracy change reflects a change in agents' stated answers, and how much is a scoring artifact caused by a fixed parser accepting some answer formats but not others?} Second, studies test different models and tasks, and compare debate against different baselines. Some compare the debate's final team answer with one answer produced without debate. Others compare it with the vote over the agents' first-round answers, which does not account for the additional calls made in later debate rounds. A fair comparison should therefore compare debate with a vote over independently generated answers produced using the same total number of model calls. \textbf{(2) Against a vote that uses as many calls, does debate help, across models and problem sets, and what decides the answer?} Third, a debate's outcome mixes many influences, as every agent reads several peers over several rounds. \textbf{(3) How is a single agent affected by what it reads (a peer's solution, its correctness, the strength of its author, the label on it), and do these effects explain debate?}

We re-run four published debate pipelines and conduct new controlled experiments with six open-weight models on GSM8K, MATH, MMLU-Pro and SuperGPQA. We analyze these experiments with a common accounting framework. We write a measured debate effect as the sum of three performance components (Eq.~\ref{eq:decomp}) plus scoring error: the net change in the accuracy of individual answers (\emph{correction}); the change in voting's benefit when interaction makes agents' answers more alike, holding the number of answers fixed (\emph{dependence}); the loss from voting over the agents' few final answers instead of as many independent samples as the debate makes calls (\emph{vote size}); and the change in how often the scorer misreads answers (\emph{scoring error}). This refines the coordination--compute accounting identity of \citet{sajjadi2026pace} for our debate and equal-call baselines, and is related to the recovery--damage decomposition of \citet{zhao2026whendebatehelps}. We measure every term and link them to controlled single-agent experiments. Question (1) concerns the scoring term, question (2) the balance among the others, and question (3) the behaviour behind correction and dependence. Our findings:

\begin{itemize}[leftmargin=1.5em,itemsep=1pt]
\item \textbf{Measurement (\S\ref{sec:measure}).} Agents copy answer formats that fixed parsers may miss. A validated reader removes the apparent Debate-or-Vote decline; correcting shared seeds and a missing chat reply marker reverses the apparent DMAD gain into a 3.9-point Qwen2.5 decline. On the 100 hardest audited outputs, human labels move no estimate by more than 0.2\pp.
\item \textbf{Benefit (\S\ref{sec:sampling}).} Qwen3.8 debate beat equal-call sampling on MATH at 4,096 tokens by 3.1\pp, but matched private revision performed the same and the gain fell to 0.5\pp at 8,192 tokens. Qwen2.5 lost significantly on MATH, showed no detectable MMLU-Pro difference, and additional unadjusted Llama comparisons favoured sampling. Communication raised individual-answer accuracy by 1.5\pp and reduced the voting benefit by 1.6\pp for Qwen3.8 at 4,096 tokens; the corresponding pairs were $+4.4$ and $-6.0$\pp for Qwen2.5, and $+1.2$ and $-0.8$\pp for Qwen3.8 at 8,192 tokens.
\item \textbf{Mechanism (\S\ref{sec:selection}).} Weaker models often adopted correct solutions from stronger models. Qwen3.8 adopted a wrong weaker-peer answer in 0--3\% of the 169--329 cases in which its own answer was right and the peer answer was wrong. Labelling a fixed solution as its own reduced Gemma retention by 17.5\pp but changed accuracy by only 3.5\pp; Qwen3.8 was unaffected. A one-parameter plurality-adoption null reproduces convergence in all eight debate settings and the total debate effect in five, better than a simulation built from measured one-step reviews; the latter is better only for Qwen3.8, most clearly on MATH, where agents often corrected themselves without a right peer.
\end{itemize}

\noindent Code, prompts, frozen protocols and raw outputs will be released.

\section{Related work}
\label{sec:related}

\paragraph{Four unresolved conflicts.} Prior studies disagree on whether debate beats sampling, peers correct or spread errors, models favour answers presented as their own, and revision improves answers rather than only measured scores. Because models, tasks, budgets, scorers and baselines vary, we jointly audit these claims with validated answer reading, equal-call sampling, matched private revision and fixed-solution interventions.

\paragraph{Does debate beat independent sampling?} Early debate systems reported gains from agents exchanging solutions \citep{du2024debate,liang2024divergent,chen2024reconcile}; later work found sensitivity to hyperparameters, little benefit beyond voting or lower accuracy \citep{smit2024mad,choi2025debate,wynn2025talk,zhu2026dmad}. Re-auditing nine studies, \citet{sajjadi2026pace} found that multi-agent systems on average fell below sampled or budget-matched baselines, and showed that debate beats a token-matched sampling frontier only if its per-agent accuracy clears a hurdle that grows with the correlation of its answers. By contrast, \citet{zhao2026whendebatehelps} found that four agents proposing answers and completing three verification-and-revision rounds beat a 20-sample vote on average for Qwen3-4B and OLMo-3-7B. Their debate used 16 generations and the final plurality, with a judge only for ties; selected weight-perturbed variants improved it further. This establishes that their protocol can beat sampling, but without matched private revision does not isolate communication as the cause.

\paragraph{Do peers correct errors or spread them?} Scripted unanimous wrong answers overturn roughly 20--70\% of initially correct answers, and mitigation often reduces receptivity to right peers as well \citep{weng2025benchform,qu2026mislead,hussain2026frontier}. Authority labels and in-group peers can amplify conformity, whereas out-group peers reduce it \citep{qu2026mislead,soffer2026identity}, while even a bare answer statement produces much of the effect \citep{hu2026speakerfree}. In real debate, agents converge on majorities and may switch from right to wrong \citep{estornell2024debate,wynn2025talk}. Controlled real messages give a bridge: altering only an LLM message's conclusion changed the receiver in four of nine settings, whereas its speaker label did not \citep{gong2026upstream}; a stronger reviewer shown a weaker answer also remained 3.1 points below answering alone \citep{zhang2026review}. We retain real stored solutions while controlling correctness, strength, labels and order.

\paragraph{Does a model prefer its own answer?} Judges favour their own unlabelled summaries \citep{panickssery2024selfpref}; the label ``your own selection'' can also raise ratings regardless of authorship \citep{chae2026labels}, although explicit ownership labels sometimes have little effect \citep{khullar2026selfattribution}. We instead measure which fixed answer a model retains when revising.

\paragraph{Does revision improve answers, and what is measured?} Models may abandon correct answers when challenged, and revision without external feedback rarely improves accuracy \citep{sharma2024sycophancy,huang2024selfcorrect}. Position bias and answer extraction can independently change reported scores \citep{zheng2023judging,biderman2024lessons}.

\section{Setup}
\label{sec:setup}

\paragraph{Models.} Qwen2.5-7B-Instruct \citep{qwen2025qwen25} (BF16), Llama-3.1-8B-Instruct \citep{grattafiori2024llama3} (BF16), Mistral-7B-Instruct-v0.2 \citep{jiang2023mistral} (BF16), Mistral-Small-3.1-24B (W4A16), Gemma-3-27B-it \citep{gemma2025gemma3} (W4A16) and Qwen3.8-27B \citep{qwen2026qwen38} (community AWQ INT4 checkpoint, thinking off). All run on vLLM 0.29 \citep{kwon2023vllm} from a pinned image, offline.

\paragraph{Model strength.} We call one model stronger when its first solutions are more accurate on the task. On 600 MATH Level 4--5 problems, the six models ranked Qwen3.8-27B 88.6\%, Gemma-3-27B 84.6\%, Qwen2.5-7B 65.2\%, Mistral-Small 58.2\%, Llama-3.1-8B 38.1\% and Mistral-7B 5.8\%; all peer-harness pairs differed significantly. The debate harness gave the same ordering, but did not separate Qwen3.8 from Gemma or Qwen2.5 from Mistral-Small (1.2 and 1.5 points; both \(p=.39\)). The strong--weak experiments use Qwen3.8, Qwen2.5 and Llama; their MMLU-Pro order is also the same (81.0, 56.0 and 50.7\%).

\paragraph{Tasks.} GSM8K, grade-school math word problems (test set; \citealp{cobbe2021gsm8k}); MATH \citep{hendrycks2021math}, competition math, restricted to the two hardest levels (4 and 5) and to problems whose answer is an integer, so that answers can be compared exactly; and MMLU-Pro \citep{wang2024mmlupro}, multiple-choice questions with up to ten options in 14 subjects. We drop MMLU-Pro's math subject, which MATH already covers, and number the options 1, 2, \ldots\ instead of lettering them, so that in every task the answer is an integer and is read the same way. SuperGPQA \citep{du2025supergpqa}, graduate-level multiple-choice questions in 285 disciplines with 4--10 options, is used to compare Qwen3.8 debate with equal-call sampling and private revision.

\paragraph{Debate harness.} $N$ agents (five, or three in the mixed-team experiment) answer independently at round 0 and then debate for three rounds. In each debate round, every agent receives one new prompt with the question, every other agent's reasoning and answer from the previous round, and its own previous response; agents are identified only by number, and there is no chat history. We use the DMAD prompts \citep{zhu2026dmad}, which ask each agent to end with its answer in answer tags, with temperature 1.0, top-$p$ 0.9 and a separate seed for each agent and round. We normally cap each response at 2,048 new tokens. A Qwen2.5 MATH follow-up raises the cap to 4,096 to test whether the default limit affects the result. The cross-model and Qwen3.8 MATH experiments also use 4,096 because 21\% of Qwen3.8's preliminary solutions reached the 2,048-token cap; one Qwen3.8 experiment additionally tests 8,192. The SuperGPQA experiment uses 40,960 new tokens and a 262,144-token context so that six long solutions fit in one debate prompt; all other experiments use a 32,768-token context (Appendix~\ref{app:tokens}).

\paragraph{Reading answers and the team vote.} Our parser first reads the required answer tags. If none is found, a blind Gemma-3-27B reader sees the output without the question or correct answer and returns the stated final answer, or none. In representative Qwen2.5 and Qwen3.8 MATH experiments, parser failures fell from about 9--10\% at round 0 to below 5\% later; Gemma reduced the residual rates to 4.4\% or less. Section~\ref{sec:audit} validates this \emph{two-stage reading}. The team prediction is the plurality among extracted numeric answers; unread outputs cast no vote. If $k$ answers tie for the largest count, a correct answer among them receives $1/k$ credit, equivalent to uniform tie-breaking. A round with no extracted answers scores zero.

\paragraph{One-step peer review and private revision.} Each model first solves a problem alone and its solution is stored (temperature 0.7, top-$p$ 0.95, top-$k$ 20). In \emph{peer review}, it then sees its own solution and one stored solution from another model or an independent sample from itself; the author is not identified. In \emph{private revision}, it reconsiders only its own solution. Each condition ends after one review, without another agent, later round or team vote, and returns a schema-constrained JSON answer, so no parser is needed. For the direct test of peer benefit, we compare one private-revision prompt with three peer-review framings on the same MMLU-Pro disagreement problems, using the same stored reviewer answer, seeds, decoding settings and JSON schema. The peer-review conditions add a Qwen2.5 solution, present two labelled blocks whose labels and order depend on the framing, and ask the model to review both; private revision presents only the reviewer's answer and asks the model to reconsider it. The contrast therefore tests complete review policies, not the isolated causal effect of peer content.

\paragraph{Baseline for debate.} A debate with five agents and four rounds (round 0 and three debate rounds) makes 20 model calls per problem; with three agents, 12. The \emph{vote with debate} is the team answer from the agents' final-round answers. The \emph{vote without debate}, or \emph{equal-call vote}, is over as many independent samples, each answering once without reading another answer \citep{wang2023selfconsistency}. (The re-runs in \S\ref{sec:measure} follow the papers and use the vote over round-0 answers.) It is equal in calls, not in compute: full-reasoning debate read 7--27 times as many input tokens (Appendix~\ref{app:debate}), and for Qwen3.8 used 2 times the GPU time. Our matched multi-round private-revision control reuses the debate arm's exact stored round-0 responses and keeps the model, seeds, decoding settings and three later rounds fixed. In rounds 1--3, its prompt removes the peer responses and the instructions that refer to them, so each agent sees only its own previous reasoning and answer (Appendix~\ref{app:prompts}).

\paragraph{Decomposing a debate effect.} Following the accounting identity of \citet[Eqs.~5--6]{sajjadi2026pace}, we compare a debate that makes $4n$ calls but votes over $n$ final answers with a baseline that votes over $4n$ independent answers. Let $A_D$ and $V_D$ be the mean individual-answer and team-vote accuracy in the final debate round. We estimate the accuracy $A_I$ of one independent answer by averaging correctness over the $4n$ separately generated answers in the equal-call baseline; it is not the debate agents' round-0 accuracy. We leave $A_I$ unindexed because it is per-answer accuracy; only vote accuracy depends on how many answers are combined. Let $V_{I,n}$ be the expected vote accuracy over $n$ answers from this independent pool and $V_{I,4n}$ its equal-call vote accuracy. We estimate $V_{I,n}$ from 400 random subsets per problem. Then
\begin{equation}
\underbrace{V_D-V_{I,4n}}_{\text{debate effect}}=\underbrace{(A_D-A_I)}_{\text{correction}}+\underbrace{\bigl[(V_D-A_D)-(V_{I,n}-A_I)\bigr]}_{\text{dependence}}+\underbrace{(V_{I,n}-V_{I,4n})}_{\text{vote size}}.
\label{eq:decomp}
\end{equation}
Correction measures whether a final debate answer is better than one independent answer; it can include private revision and therefore does not by itself establish a peer benefit. Dependence compares what voting adds to $n$ debate answers with what it adds to $n$ independent answers, and becomes negative when convergence removes useful diversity. Vote size is the cost of voting over $n$ rather than $4n$ answers and contains no communication effect. We developed the dependence--vote-size split after inspecting the results. This identity separates three observed performance terms; any arm difference in answer-reading error is an additional scoring term, estimated in Section~\ref{sec:measure}.

\paragraph{Study sequence and statistics.} We first ran the original authors' released code and configurations. We then modified or extended those pipelines to test the questions raised by the re-runs across models and datasets. We describe each experiment when it first appears, including what we changed and which comparison it tests. We also state there when an analysis was developed after inspecting the outputs. Table~\ref{tab:study-index} gives an overview of the models, tasks and sample sizes. Comparisons are paired over problems. We report 95\% bootstrap intervals over problems (20,000 draws) and two-sided exact McNemar or sign-flip tests, with Holm correction across each planned group of comparisons \citep{holm1979}; ``significant'' means significant after correction. Runs used RTX A6000 GPUs, vLLM 0.29, pinned environments and independent per-call seeds.

\begin{table}[t]
\centering
\scriptsize
\caption{Overview of the experimental questions, models, tasks and sample sizes. Sample size is the number of problems per task unless noted. Study letters are used in later tables and appendices.}
\label{tab:study-index}
\resizebox{\linewidth}{!}{%
\begin{tabular}{L{3.4cm}L{2.2cm}L{8.6cm}}
\toprule
Question & Studies & Models, tasks and sample \\
\midrule
Published-pipeline re-runs & -- & Qwen2.5; GSM8K, MATH and MMLU-Pro; 300 problems per task \\
Debate versus sampling and revision & H, HB, M; D, X, Y, Z, Zm & Qwen2.5 on MATH (H, HB) and MMLU-Pro (M), 300 problems per task; Qwen3.8 plus a Qwen2.5 control on MATH (D, Z, Zm), MMLU-Pro (X) and SuperGPQA (Y), 600 problems per task \\
Peer strength & Q, W, P & Six-model screen; Qwen3.8, Qwen2.5 and Llama on MATH and MMLU-Pro, including mixed teams (W); Gemma and Qwen on GSM8K or MMLU-Pro; 600--1,500 problems per task \\
Labels and order & J, K, L & Gemma, Qwen2.5 and Qwen3.8; GSM8K, MATH and MMLU-Pro; 558--1,500 disagreements \\
From one review to multi-round debate & W; outputs of H, D, M, X, W & Qwen2.5, Qwen3.8 and Llama; MATH and MMLU-Pro; 300--600 problems per task \\
\bottomrule
\end{tabular}}
\end{table}

\section{Measurement: agents copy answer formats, and parsers misread them}
\label{sec:measure}

This section asks whether a measured accuracy change reflects a change in agents' answers or a change in whether the scorer recognizes their format. We examine natural format drift, intervene on format alone and re-read four published pipelines with one validated procedure.

We re-ran Debate-or-Vote \citep{choi2025debate}, DMAD \citep{zhu2026dmad}, \citet{wynn2025talk} and \citet{du2024debate} from their released code. We then changed one component at a time: answer reading, the wrapper that calls the model or the rule for tied votes. This isolates the effect of each implementation choice within our generated outputs (Table~\ref{tab:reruns}). Because the original outputs and some original models or services are unavailable, differences between our endpoints and the papers' endpoints are not evidence that the papers are wrong.

\paragraph{Released parsers miss answers in debate outputs.} In our Debate-or-Vote re-run, the released parser's unreadable rate doubled across rounds. Our two-stage reader, developed for this reanalysis and validated below against human labels, first applies our parser to the required answer tags; if no answer is found, a blind Gemma-3-27B extractor reads the response without seeing the question or reference answer. Its unreadable rate remained at 2--3\% (Figure~\ref{fig:parse}). Two recurring formats that released parsers can mishandle became more common during debate. Backslash-escaped answer delimiters, such as \texttt{\textbackslash\{final answer: 42\textbackslash\}} instead of \texttt{\{final answer: 42\}}, rose from 4.6\% to 19.5\%, while repetition loops containing the final-answer field at least five times rose from 1.1\% to 33.3\%. To test format without changing content, we retained the reasoning prefix from each of 300 real Qwen2.5 GSM8K outputs and appended the same known numerical answer in different forms. For each released codebase, we used its requested form and 11 common variations, changing only the characters around the answer or repeating its field; the reasoning prefix and answer value never changed. Every released parser failed on at least one form; the most robust, from When Debate Helps \citep{zhao2026whendebatehelps}, recognized 11 of 12. The natural outputs show that parser-sensitive formats occur during debate, and the matched rewrites show that format alone can cause a parser to miss an otherwise readable answer (Appendix~\ref{app:pipeline}).

\paragraph{Validating our replacement reader.}\label{sec:audit} Because the conclusions below depend on answers recovered by our two-stage reader, we checked its readings against human judgments on the most difficult cases that could change a team vote. Two people independently read 100 Qwen2.5 outputs on which our parser and Gemma disagreed. After resolving their disagreements, the two-stage reader matched all 50 MMLU-Pro labels and 40 of 50 MATH labels. Replacing its readings with the human labels changes no effect estimate by more than 0.2\pp and no significance decision. Parser-only sensitivity checks also leave the Qwen3.8 results unchanged. The human audit does not cover Qwen3.8 or Llama; Appendix~\ref{app:audit} reports the full validation and residual uncertainty.

\paragraph{Agents copy parser-incompatible formats.} The format stress test above shows that the released parser can miss an answer because of how it is written. We next test whether a peer can cause an agent to produce the same unreadable format. We selected 130 GSM8K problems for which all five Qwen2.5 round-0 responses ended with the requested \texttt{\{final answer: X\}} field and were readable by the released parser. One agent then reviewed its own response and the other four responses using the released Debate-or-Vote round-1 prompt. In the clean condition, the four peer responses were unchanged. In the intervention conditions, we changed only the peers' final answer field: we replaced \texttt{\{final answer: X\}} with \texttt{\textbackslash\{final answer: X\textbackslash\}} for one or all four peers and, in the repetition condition, appended 20 copies of the escaped field using a loop pattern observed in the debate logs. The peers' reasoning and answer value remained identical, and each clean--edited comparison used the same decoding seed. Compared with clean peers, one escaped peer increased the rate of unreadable reviewer outputs by 5.3\pp, four escaped peers by 37.2\pp and four peers with repetition loops by 91.6\pp. Yet the reviewer's answer accuracy under our two-stage reader remained 93.0\% in both the clean and four-loop conditions. Thus the intervention changed how the reviewer wrote its answer, not which answer it gave: agents can copy a peer's parser-incompatible format, causing the released parser to count an unchanged answer as wrong. The effect was weaker with a chat template and with Mistral-Small and Gemma.

\paragraph{Rescoring identical outputs isolates measurement error.} In Table~\ref{tab:reruns}, each Reader row differs from the row above it only in how answers are extracted. This change turns the apparent Debate-or-Vote decline from 5.4 points into a 0.4-point increase. It also changes both DMAD endpoint scores substantially. Answer reading can therefore change both reported accuracy and the apparent effect of debate, although it cannot explain why agents change their stated answers.

\begin{table}[t]
\centering
\small
\caption{Re-runs of published debate studies on GSM8K: team accuracy at round 0 and the final round (\%), followed by the change in percentage points with a 95\% CI. Rows are cumulative within each block. \textbf{Tie}: tied votes split credit; \textbf{Reader}: our two-stage answer reader; \textbf{Seed}/\textbf{Chat}: independent per-call seeds and the missing chat reply marker. For Llama DMAD, $-11.8$ accepts answers in unclosed tags; requiring a closing tag gives $+0.8$\ci{$-4.6$}{$+6.1$}.}
\label{tab:reruns}
\footnotesize
\setlength{\tabcolsep}{4pt}
\begin{tabular}{L{5.0cm}L{5.0cm}cl}
\toprule
Study (model; agents, rounds) & Row & Round 0 $\to$ final & Change \\
\midrule
Debate-or-Vote (Qwen2.5-7B; 5, 5) & paper (majority vote $\to$ debate) & 94.0 $\to$ 83.3 & $-10.7$ \\
 & released code (random tie-break) & 91.7 $\to$ 86.7 & $-5.0$\ci{$-9.0$}{$-1.0$} \\
 & released + Tie & 92.0 $\to$ 86.7 & $-5.4$\ci{$-9.2$}{$-1.7$} \\
 & released + Tie + Reader & 92.6 $\to$ 93.0 & $+0.4$\ci{$-2.1$}{$+3.0$} \\
\midrule
DMAD (Qwen2.5-7B; 5, 5) & paper (majority vote $\to$ debate) & 90.8 $\to$ 84.7 & $-6.1$ \\
 & released code & 72.3 $\to$ 82.3 & $+10.0$\ci{$+5.3$}{$+15.0$} \\
 & released + Seed: a random seed per agent & 85.7 $\to$ 86.0 & $+0.3$\ci{$-2.7$}{$+3.3$} \\
 & released + Seed + Chat: reply marker & 88.3 $\to$ 83.0 & $-5.3$\ci{$-8.7$}{$-2.3$} \\
 & released + Seed + Chat + Reader & 93.6 $\to$ 89.7 & $-3.9$\ci{$-7.0$}{$-1.0$} \\
\midrule
DMAD (Llama-3.1-8B; 5, 5) & paper (majority vote $\to$ debate) & 87.0 $\to$ 85.0 & $-2.0$ \\
 & released code & 42.0 $\to$ 67.0 & $+25.0$\ci{$+18.0$}{$+31.7$} \\
 & released + Seed + Chat & 75.0 $\to$ 73.0 & $-2.0$\ci{$-7.3$}{$+3.3$} \\
 & released + Seed + Chat + Reader & 88.3 $\to$ 76.5 & $-11.8$\ci{$-16.3$}{$-7.3$} \\
\midrule
Wynn (1 Llama + 2 Mistral; 3, 2) & paper (majority vote $\to$ debate) & 61.0 $\to$ 64.8 & $+3.8$ \\
 & released code, models served locally & 81.0 $\to$ 68.0 & $-13.0$\ci{$-17.2$}{$-8.8$} \\
 & released + Reader & 82.4 $\to$ 69.4 & $-13.0$\ci{$-17.0$}{$-9.0$} \\
 & released + Reader + Tie & 67.8 $\to$ 68.5 & $+0.6$\ci{$-2.7$}{$+4.0$} \\
\midrule
Wynn (2 Llama + 1 Mistral; 3, 2) & paper (majority vote $\to$ debate) & 82.6 $\to$ 75.8 & $-6.8$ \\
 & released code, models served locally & 86.2 $\to$ 77.8 & $-8.4$\ci{$-11.8$}{$-5.2$} \\
\bottomrule
\end{tabular}
\end{table}

\paragraph{What the re-runs show.} The published endpoint scores are not recovered exactly, but unavailable original outputs, models and services prevent attributing those gaps to errors in the papers. More importantly, controlled changes within our re-runs reverse several conclusions. Rescoring identical Debate-or-Vote outputs changes a 5.4-point decline into a 0.4-point increase. Correcting shared seeds and the missing chat reply marker changes the Qwen DMAD result from a 10.0-point gain to a 5.3-point decline; our reader gives a 3.9-point decline. The Wynn result changes sign under an explicit tie rule, and the Llama DMAD result depends on whether unclosed tags count as answers. Debate effects therefore require validated generation, answer reading and aggregation; after those checks, the effects still have no common direction.

\section{Benefit: debate against independent samples, across models and tasks}
\label{sec:sampling}

This section answers question (2). With every output read by the same procedure, we compare debate with equal-call sampling for three models on MATH and MMLU-Pro and for Qwen3.8 on SuperGPQA. We exclude GSM8K from these main comparisons because its independent-sampling vote was already 93--95\% accurate and a preliminary experiment found no debate gain.

\paragraph{Only one main comparison favours debate.} Qwen2.5 loses significantly to equal-call sampling on MATH and shows no detectable difference on MMLU-Pro. Qwen3.8 gains 3.1\pp on MATH but shows no detectable gain on MMLU-Pro or SuperGPQA. Additional, unadjusted Llama comparisons also favour sampling. Thus Qwen3.8 on MATH is the only significant debate gain among the main comparisons.

\paragraph{Why the signs differ.} Equation~\ref{eq:decomp} and the Correction, Dependence and Vote size columns of Table~\ref{tab:why} show a common pattern. Correction is positive in seven of nine settings: the agents' final individual answers are usually more accurate than independent answers. Dependence is negative in every setting because debate makes the final answers more alike and reduces what voting adds. Vote size is also non-positive in every setting because debate makes many calls but votes over only the few final answers. For Qwen2.5, the two negative terms exceed the positive correction; for Llama, correction is also negative. Qwen3.8 is the exception on MATH, where correction exceeds both costs and produces the only significant gain among the main comparisons. For Qwen3.8 on MMLU-Pro and SuperGPQA, the three terms nearly cancel. Debate therefore fails to outperform the equal-call vote in most settings even though it often improves individual answers.

\paragraph{The MATH gain does not isolate a benefit from communication.} To isolate the effect of seeing peers, debate and matched private revision used exactly the same five stored round-0 responses for each problem, including the same reasoning and answers. Both conditions then used Qwen3.8 with the same seeds, decoding settings and three revision rounds. In debate, each agent saw its own previous response and the other four agents' responses; in private revision, it saw only its own response, with peer-related instructions removed. At 4,096 tokens, debate and matched private revision exceeded the equal-call vote by 3.1 and 3.2\pp. Their direct paired difference was $-0.1$\pp\ci{$-0.8$}{$+0.7$}, so access to peers did not improve the team vote and the interval excludes a gain larger than 0.7 points. Reading peers did improve individual answers by 1.5\pp, but it reduced the benefit of voting by 1.6\pp, leaving no net gain over private revision. At 8,192 tokens, debate beat sampling by only 0.5\pp and again did not reliably outperform matched private revision (Table~\ref{tab:z}).

\paragraph{More initial disagreement does not guarantee a debate gain.} Qwen3.8's independent answers disagreed more often on SuperGPQA than on MATH: its first five independent answers were unanimous on 55\% of SuperGPQA problems, against 85\% of MATH problems, and a 20-sample vote added 4.1\pp over one answer, against 2.8\pp on MATH. Yet debate exceeded equal-call sampling by only 1.4\pp and matched private revision by 2.0\pp. Neither comparison was significant after Holm correction. More disagreement among first answers therefore did not produce a reliable debate gain; the private-revision contrast is the closest evidence of a peer-reading advantage, but remains inconclusive (Table~\ref{tab:z}).

\begin{table}[t]
\centering
\small
\caption{Decomposition of final debate relative to equal-call sampling (Eq.~\ref{eq:decomp}). Differences are percentage points with 95\% paired bootstrap intervals. H and M use 2,048 tokens, Y uses 40,960 and all other rows use 4,096. Llama has many unread outputs, especially on MATH; votes omit these outputs, whereas individual-answer accuracy counts them as wrong, so its correction--dependence split is sensitive to answer reading.}
\label{tab:why}
\resizebox{\linewidth}{!}{%
\begin{tabular}{lllcrrrrrllll}
\toprule
Task & Model & Agents & Study & $A_I$ & $V_I$ & $V_I^{(n)}$ & $A_D$ & $V_D$ & Correction & Dependence & Vote size & $V_D - V_I$ \\
\midrule
\multirow{4}{*}{MATH} & Qwen2.5-7B & 5 & H & 59.1 & 73.4 & 67.8 & 65.3 & 66.8 & $+6.3$\ci{$+3.2$}{$+9.4$} & $-7.3$\ci{$-8.8$}{$-5.8$} & $-5.5$\ci{$-7.6$}{$-3.6$} & $-6.5$\ci{$-10.3$}{$-2.9$} \\
 & Qwen3.8-27B & 5 & D & 93.0 & 95.8 & 95.5 & 98.8 & 98.8 & $+5.8$\ci{$+4.4$}{$+7.3$} & $-2.5$\ci{$-3.2$}{$-1.9$} & $-0.2$\ci{$-0.7$}{$+0.2$} & $+3.1$\ci{$+1.7$}{$+4.7$} \\
 & Qwen3.8-27B & 3 & W & 93.2 & 96.3 & 95.3 & 98.3 & 98.3 & $+5.1$\ci{$+3.4$}{$+7.1$} & $-2.1$\ci{$-2.7$}{$-1.5$} & $-1.0$\ci{$-1.8$}{$-0.2$} & $+2.1$\ci{$+0.3$}{$+4.0$} \\
 & Llama-3.1-8B & 3 & W & 32.7 & 51.7 & 39.1 & 31.9 & 34.4 & $-0.8$\ci{$-4.3$}{$+2.8$} & $-3.9$\ci{$-5.5$}{$-2.4$} & $-12.5$\ci{$-15.1$}{$-10.0$} & $-17.3$\ci{$-22.2$}{$-12.4$} \\
\midrule
\multirow{4}{*}{MMLU-Pro} & Qwen2.5-7B & 5 & M & 51.3 & 59.6 & 56.2 & 55.0 & 54.7 & $+3.7$\ci{$-0.2$}{$+7.5$} & $-5.2$\ci{$-6.9$}{$-3.6$} & $-3.4$\ci{$-5.3$}{$-1.6$} & $-4.9$\ci{$-10.0$}{$+0.0$} \\
 & Qwen3.8-27B & 5 & X & 80.0 & 82.7 & 82.1 & 83.4 & 83.3 & $+3.4$\ci{$+1.9$}{$+5.1$} & $-2.2$\ci{$-2.9$}{$-1.5$} & $-0.6$\ci{$-1.3$}{$+0.1$} & $+0.7$\ci{$-1.2$}{$+2.5$} \\
 & Qwen3.8-27B & 3 & W & 81.0 & 83.5 & 82.4 & 83.6 & 83.7 & $+2.5$\ci{$+0.6$}{$+4.6$} & $-1.2$\ci{$-2.0$}{$-0.4$} & $-1.2$\ci{$-2.3$}{$-0.2$} & $+0.1$\ci{$-2.2$}{$+2.4$} \\
 & Llama-3.1-8B & 3 & W & 45.8 & 58.5 & 51.6 & 42.9 & 45.6 & $-2.9$\ci{$-6.9$}{$+1.1$} & $-3.1$\ci{$-5.1$}{$-1.2$} & $-6.8$\ci{$-9.1$}{$-4.6$} & $-12.9$\ci{$-18.7$}{$-7.1$} \\
\midrule
SuperGPQA & Qwen3.8-27B & 5 & Y & 57.2 & 61.3 & 60.3 & 62.1 & 62.7 & $+4.9$\ci{$+2.9$}{$+6.9$} & $-2.4$\ci{$-3.2$}{$-1.6$} & $-1.0$\ci{$-2.0$}{$-0.1$} & $+1.4$\ci{$-0.9$}{$+3.8$} \\
\bottomrule
\end{tabular}
}
\end{table}

\begin{table}[t]
\centering
\small
\caption{Debate and matched controls on 600 MATH problems and 600 SuperGPQA problems, in pp with 95\% paired bootstrap CIs. Left: final vote relative to the equal-call 20-sample vote. Right: debate relative to private revision; matched controls share the stored round-0 texts. Parentheses mark the comparisons chosen before the full runs; one-answer and voting-benefit differences were additional planned analyses. Z denotes private revision from its own round-0 answers; Matched denotes private revision from the debate's stored round-0 texts. Dashes denote conditions not run on SuperGPQA.}
\label{tab:z}
\resizebox{\linewidth}{!}{%
\begin{tabular}{llrllllll l}
\toprule
& & & \multicolumn{3}{c}{Against the equal-call vote} & \multicolumn{4}{c}{Debate minus private revision} \\
\cmidrule(lr){4-6}\cmidrule(lr){7-10}
& & & & \multicolumn{2}{c}{Private revision} & \multicolumn{2}{c}{Vote} & \multicolumn{2}{c}{Matched} \\
\cmidrule(lr){5-6}\cmidrule(lr){7-8}\cmidrule(lr){9-10}
Model & Tokens & $V_I$ & Debate & Z & Matched & Z & Matched & One answer & What voting adds \\
\midrule
Qwen3.8-27B & 4,096 & 95.8 & $+3.1$\ci{$+1.7$}{$+4.7$} & $+2.6$\ci{$+1.4$}{$+3.9$} & $+3.2$\ci{$+1.9$}{$+4.6$} & $+0.5$\ci{$-0.3$}{$+1.4$} (Z1) & $-0.1$\ci{$-0.8$}{$+0.7$} (Zm1) & $+1.5$\ci{$+0.7$}{$+2.3$} & $-1.6$\ci{$-2.2$}{$-0.9$} \\
Qwen2.5-7B & 4,096 & 76.0 & $-6.9$\ci{$-9.9$}{$-3.9$} (Z2) & $-2.9$\ci{$-5.3$}{$-0.6$} & $-5.3$\ci{$-7.7$}{$-2.9$} & $-3.9$\ci{$-6.7$}{$-1.2$} & $-1.6$\ci{$-4.2$}{$+0.9$} (Zm3) & $+4.4$\ci{$+2.3$}{$+6.6$} & $-6.0$\ci{$-7.6$}{$-4.5$} \\
Qwen3.8-27B & 8,192 & 98.5 & $+0.5$\ci{$-0.2$}{$+1.3$} (Z4) & $-0.1$\ci{$-0.8$}{$+0.8$} & $+0.2$\ci{$-0.5$}{$+0.8$} & $+0.6$\ci{$+0.1$}{$+1.2$} (Z5) & $+0.3$\ci{$-0.3$}{$+1.0$} (Zm2) & $+1.2$\ci{$+0.5$}{$+1.9$} & $-0.8$\ci{$-1.4$}{$-0.3$} \\
Qwen3.8-27B (SuperGPQA) & 40,960 & 61.3 & $+1.4$\ci{$-0.9$}{$+3.8$} (Y1) & -- & $-0.6$\ci{$-2.6$}{$+1.3$} (Y3) & -- & $+2.0$\ci{$+0.1$}{$+4.0$} (Y2) & $+3.3$\ci{$+1.6$}{$+5.1$} & $-1.2$\ci{$-2.6$}{$+0.1$} \\
\bottomrule
\end{tabular}
}
\end{table}

\paragraph{Mixed teams.} Llama agents gained 35--63\pp from two Qwen3.8 teammates, Qwen3.8 agents changed by at most 1.3\pp, and no mixed team beat Qwen3.8's own 12-sample vote significantly (Appendix~\ref{app:w}).

\paragraph{Relation to earlier work.} The Qwen2.5 and Llama results agree with \citet{huang2024selfcorrect,choi2025debate,wynn2025talk,sajjadi2026pace}; the Qwen3.8 result at 4,096 tokens agrees with \citet{zhao2026whendebatehelps}, whose four-agent, three-round plurality averaged above a 20-sample vote with Qwen3-4B. The matched debate and private-revision experiments show why such a comparison also needs private revision: a debate can beat sampling even when reading peers adds nothing over revising alone.

\section{Mechanism: what an agent takes from what it reads}
\label{sec:selection}

The preceding sections show that debate succeeds only when correction outweighs the loss of voting benefit. We now test how a new input changes an agent's decision. In a one-step review, an agent that has already answered reads one additional solution and answers again. We vary who wrote that solution, its label and its position, and compare cases in which it is right or wrong. For each review we record whether the agent keeps its answer, adopts the new answer or gives a third answer. These decisions are the building blocks of correction and convergence in full debate.
\subsection{Answers flow mainly from stronger to weaker models}
\label{sec:strength}

\begin{figure}[t]
\centering
\includegraphics[width=0.7\linewidth]{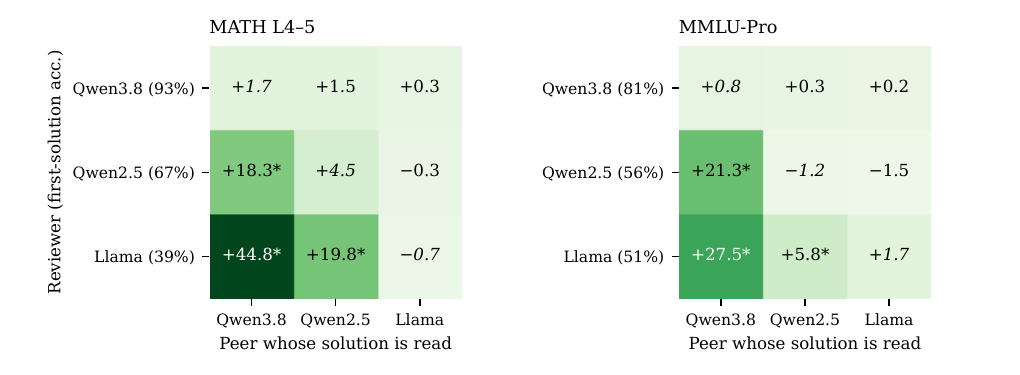}
\caption{Effect of reading one peer solution on the reviewer's accuracy (pp; study W, 600 problems per task). Each reviewer (row) first solved the problem alone, then answered again after seeing either its own first solution plus one solution by the peer model (column) or its own first solution alone (private revision). Each cell is the reviewer's accuracy in the first condition minus the second; the peer does not revise. Row labels give first-solution accuracy. Stars: significant after Holm correction over the six off-diagonal comparisons, chosen before the full runs. Italic diagonal cells (additional analyses) use a second sample from the reviewer's own model as the peer.}
\label{fig:strength}
\end{figure}

\paragraph{Influence follows relative accuracy.} In the cross-model experiment, Qwen3.8, Qwen2.5 and Llama reviewed solutions from one another on 600 MATH and 600 MMLU-Pro problems (Figure~\ref{fig:strength}). Reading Qwen3.8 raised Llama's accuracy by 44.8 percentage points on MATH and 27.5 on MMLU-Pro, and raised Qwen2.5's accuracy by 18.3 and 21.3 points. Qwen2.5 helped Llama much more on MATH, where their accuracies differ substantially, than on MMLU-Pro, where they are close. Reading a weaker model did not significantly improve a stronger reviewer.

\paragraph{Strength changes both receptivity and resistance.} When Qwen3.8 was right and a weaker peer was wrong, it adopted the wrong answer in only 0--3\% of 169--329 cases. Llama was much more vulnerable: it abandoned a right answer for a wrong Qwen2.5 answer in 54\% of MATH cases and 62\% on MMLU-Pro. Qwen3.8 sometimes adopted right answers from weaker peers, but the relevant cells contain only 5--25 cases and support no firm trade-off between resistance and receptivity. The same broad asymmetry appears elsewhere: Gemma abandoned its right GSM8K answer in 19 of 64 reviews of a wrong Qwen2.5 solution.

\paragraph{Relation to earlier work.} The result agrees with evidence that larger models conform less \citep{weng2025benchform}, but shows that the balance between correction and harm depends on both reviewer and task. Qwen3.8's low receptivity on MMLU-Pro is consistent with the resistance--receptivity trade-off reported by \citet{hussain2026frontier}, but rests on only 41 cases.

\subsection{Labels change selection more than accuracy}
\label{sec:framing}

To isolate presentation from solution quality, the fixed-solution experiments held both stored solutions fixed and changed only their labels or order. The main comparison, fixed before the full run, used 640 MMLU-Pro problems on which Gemma and Qwen2.5 initially disagreed. It contrasted ownership labels---\emph{Your earlier solution} and \emph{Another solver's solution}---with neutral labels---\emph{Solution A} and \emph{Solution B}.

\paragraph{Gemma moves away from a solution labelled as its own.} Neutral labels raised Gemma's accuracy by 3.5 percentage points. More importantly, calling its solution \emph{Your earlier solution} instead of \emph{Solution A} lowered retention from 71.7\% to 54.2\%. The effect followed the label rather than the author: placing the same label on the Qwen2.5 solution reduced how often Gemma selected that solution from 9.0\% to 5.9\%. Order also mattered; under neutral labels Gemma retained its answer 14.7 points less often when it appeared first. Across all conditions, the share of problems on which Gemma kept its first answer ranged from 54\% to 90\%, while accuracy remained between 43\% and 50\%. Labels and order therefore changed which answer Gemma selected far more than whether it selected the correct one.

\paragraph{Qwen3.8 is insensitive to the same presentation changes.} Qwen3.8 showed no significant label or order effect and kept its first answer on 89--90\% of disagreements in every condition. Neither the Gemma nor Qwen3.8 review policies outperformed a vote over three independent samples from the same model. This three-sample comparison was developed after inspecting the Gemma results; for Qwen3.8, it was added to the plan before the full run. Presentation can therefore change choices without improving accuracy, and the effect differs across models.

\paragraph{Relation to earlier work.} For Gemma, our experiment showed that the label, not the solution's true author, drove the effect: Gemma selected a solution less often when it was labelled as its own. \citet{chae2026labels} also found that labels drove preference, but in the opposite direction: their self-label increased preference. Qwen3.8 agrees with reports of little effect from explicit ownership labels \citep{khullar2026selfattribution,gong2026upstream}. Gemma's preference for the second solution also reverses the first-position preference found in LLM judging \citep{zheng2023judging}.

\subsection{For stronger reviewers, reading a weaker peer does not beat private revision}
\label{sec:private}

\paragraph{A one-step test of peer benefit.} This experiment asks whether a stronger reviewer benefits from reading a weaker peer rather than reconsidering its own answer. We used the MMLU-Pro problems on which the reviewer's first answer differed from a stored Qwen2.5 answer (640 for Gemma, 650 for Qwen3.8). Each reviewer answered again in two ways: after reading its own first solution together with the Qwen2.5 solution (peer review), or after reading its own first solution alone (private revision). Peer review used three presentations fixed before the run, as were the three comparisons with private revision: neutral labels with the reviewer's solution first, neutral labels with the Qwen2.5 solution first, and the label \emph{Your earlier solution} placed on the Qwen2.5 solution. All three were slightly more accurate than private revision, but no difference was significant after Holm correction. Each difference below is peer-review accuracy minus private-revision accuracy, followed by its 95\% confidence interval: the range of true differences consistent with our data. For Qwen3.8, the differences were $+0.3$\ci{$-0.9$}{$+1.5$}, $+0.3$\ci{$-0.9$}{$+1.5$} and $+0.6$\ci{$-0.7$}{$+1.9$} points. All three intervals lie between $-2$ and $+2$ points, the margin we set before the run, so reading the Qwen2.5 solution neither raised nor lowered Qwen3.8's accuracy by 2 points or more. For Gemma, the differences were $+0.3$\ci{$-2.6$}{$+3.1$}, $+1.4$\ci{$-0.9$}{$+3.6$} and $+1.1$\ci{$-1.1$}{$+3.3$} points. These wider intervals allow peer review to lower Gemma's accuracy by up to 2.6 points or raise it by up to 3.6 points, so we cannot tell whether reading the peer helps Gemma. The net differences are small because the peer moved answers in both directions. Under neutral labels with its own solution first, Gemma gained 4.4 points on its 640 problems by adopting right Qwen2.5 answers, lost 2.7 points by abandoning its own right answers, and gained 1.5 points less than under private revision on problems where both first answers were wrong; these nearly cancel, leaving the $+0.3$ above. Qwen3.8's shifts were smaller ($+1.2$ and $-0.9$ points). This covers a stronger model reviewing a weaker peer; weaker reviewers reading Qwen3.8 did gain (\S\ref{sec:strength}).

\subsection{Can one review explain what happens over several debate rounds?}
\label{sec:bridge}

\paragraph{Purpose.} We have two kinds of evidence. A one-step review is cheap and controlled: a model that has answered a problem reads one other solution once and answers again. A real debate is not: five agents (three in study W) read all their peers' solutions for three rounds, and many influences mix, so we see the outcome but not why it happened. We ask whether a debate is nothing more than one-step behavior repeated round after round. If it is, the one-step experiments explain debate and show which behavior causes its gains and losses; if not, real debate contains something one-step reviews miss.

\paragraph{How the test works.} \emph{Step 1, probabilities from one-step reviews.} In study W, each model solved each problem twice, then reviewed its first solution alongside its second one, presented as another solver's, and gave a final answer. For each situation (own answer right or wrong, other answer right or wrong, the two the same or different) we count how often the model kept its answer, took the other answer, or gave a new right or new wrong answer. This gives one probability table per model and task. \emph{Step 2, simulated debate without model calls.} We start from a real debate's round-0 answers. In each round, every agent takes the most common answer among the other agents as its peer answer, looks up its situation and draws keep, take or new answer from that model's table. The same table is used in rounds 1, 2 and 3. \emph{Step 3, comparison.} We score the simulated debate exactly as the real one (Eq.~\ref{eq:decomp}) and compare correction, dependence and the total effect. A \emph{null simulation} replaces the table with one probability, the share of disagreeing one-step reviews in which the model took the other answer, applied regardless of correctness; it tests whether crowd-following alone reproduces debate.

\paragraph{Why agreement is not built in.} The probabilities come from separate one-step calls with their own prompt and settings; no debate outcome is used to set them. The simulation can therefore fail, and it does in several settings below. Two limits remain. Seven of the eight debates use problems that also appear in the one-step reviews; only study D uses new problems. And the simulation keeps the probabilities fixed across rounds and ignores how many peers agree, their reasoning and their identities. We designed this analysis after inspecting the debate outputs.
\begin{table}[t]
\centering
\small
\caption{Actual debate against the detailed (Study W) and null simulations of \S\ref{sec:bridge}, in pp; brackets: 95\% intervals for the detailed simulation. $V_D-V_I$: total effect against equal-call sampling.}
\label{tab:bridge}
\resizebox{\linewidth}{!}{%
\begin{tabular}{lllcrlrrlrrlr}
\toprule
& & & & \multicolumn{3}{c}{Correction} & \multicolumn{3}{c}{Dependence} & \multicolumn{3}{c}{$V_D - V_I$} \\
\cmidrule(lr){5-7}\cmidrule(lr){8-10}\cmidrule(lr){11-13}
Task & Model & Agents & Study & Actual & Study W & Null & Actual & Study W & Null & Actual & Study W & Null \\
\midrule
\multirow{4}{*}{MATH} & Qwen2.5-7B & 5 & H & $+6.3$ & $+15.6$\ci{$+12.9$}{$+18.6$} & $+7.0$ & $-7.3$ & $-8.1$\ci{$-8.9$}{$-6.5$} & $-7.0$ & $-6.5$ & $+2.0$\ci{$-0.4$}{$+5.7$} & $-5.6$ \\
 & Qwen3.8-27B & 5 & D & $+5.8$ & $+6.0$\ci{$+4.5$}{$+6.4$} & $+1.9$ & $-2.5$ & $-2.2$\ci{$-2.5$}{$-1.6$} & $-2.1$ & $+3.1$ & $+3.6$\ci{$+2.4$}{$+3.7$} & $-0.4$ \\
 & Qwen3.8-27B & 3 & W & $+5.1$ & $+5.4$\ci{$+3.4$}{$+6.0$} & $+0.4$ & $-2.1$ & $-1.7$\ci{$-2.0$}{$-1.2$} & $-1.9$ & $+2.1$ & $+2.7$\ci{$+0.6$}{$+3.0$} & $-2.5$ \\
 & Llama-3.1-8B & 3 & W & $-0.8$ & $+7.4$\ci{$+2.3$}{$+12.9$} & $+0.9$ & $-3.9$ & $-5.0$\ci{$-6.0$}{$-4.2$} & $-5.9$ & $-17.3$ & $-10.2$\ci{$-15.4$}{$-4.0$} & $-17.6$ \\
\midrule
\multirow{4}{*}{MMLU-Pro} & Qwen2.5-7B & 5 & M & $+3.7$ & $+6.3$\ci{$+2.9$}{$+10.1$} & $+3.6$ & $-5.2$ & $-5.0$\ci{$-6.0$}{$-4.0$} & $-4.7$ & $-4.9$ & $-2.1$\ci{$-5.2$}{$+1.1$} & $-4.5$ \\
 & Qwen3.8-27B & 5 & X & $+3.4$ & $+6.2$\ci{$+4.0$}{$+8.9$} & $+2.0$ & $-2.2$ & $-2.7$\ci{$-3.0$}{$-2.2$} & $-1.9$ & $+0.7$ & $+2.9$\ci{$+1.0$}{$+5.3$} & $-0.4$ \\
 & Qwen3.8-27B & 3 & W & $+2.5$ & $+4.7$\ci{$+2.6$}{$+8.2$} & $-0.5$ & $-1.2$ & $-1.3$\ci{$-1.5$}{$-0.9$} & $-1.3$ & $+0.1$ & $+2.2$\ci{$-0.0$}{$+5.8$} & $-2.9$ \\
 & Llama-3.1-8B & 3 & W & $-2.9$ & $+5.7$\ci{$+0.6$}{$+10.4$} & $+1.9$ & $-3.1$ & $-5.5$\ci{$-6.3$}{$-4.8$} & $-5.5$ & $-12.9$ & $-6.6$\ci{$-12.2$}{$-2.1$} & $-10.4$ \\
\bottomrule
\end{tabular}
}
\end{table}

\paragraph{Convergence is crowd-following; Qwen3.8's MATH correction is self-revision.} Both simulations reproduce the loss of voting benefit (dependence) within 2.4\pp in all eight settings (Table~\ref{tab:bridge}), so moving towards the peer plurality is enough to make answers alike and remove what voting adds. For the total effect, the null is closer in five settings: all four Qwen2.5 and Llama settings, and Qwen3.8's five-agent MMLU-Pro debate. There the detailed simulation overstates correction by 2.6--9.3\pp, because models recognize right answers less reliably in debate than in a single review: a right Qwen2.5 agent on MATH kept its answer against a wrong one in 70\% of one-step reviews but in only 45\% of first debate rounds. The detailed simulation is closer in the other three settings, all Qwen3.8, most clearly on MATH: it predicts correction of $+6.0$\pp against an actual $+5.8$\pp in study D, on new problems, and $+5.4$ against $+5.1$\pp in study W, whereas the null predicts $+1.9$ and $+0.4$\pp. The null can fix a wrong answer only by copying a right plurality, but in the real debate 54\% of initially wrong Qwen3.8 agents corrected their answer in round 1 even when no peer was right. Qwen3.8's MATH gain therefore came mostly from revising its own work, as matched private revision also showed (\S\ref{sec:sampling}). Because its probabilities are fixed, the detailed simulation cannot follow the fall in correction after round 1 (Table~\ref{tab:transitions}, Appendix~\ref{app:w}).

\paragraph{Correction falls after the first round, but the cause is unresolved.} In every Qwen setting, previously wrong agents became less likely to correct their answer after round 1 (Table~\ref{tab:transitions}, Appendix~\ref{app:w}). Because each rate is conditional on being wrong immediately before that round, the decline is not simply due to fewer errors remaining. The remaining errors may be harder, have less support from correct peers or be reinforced by a wrong consensus; our experiments do not separate these explanations. Qwen3.8 rarely lost a right answer, whereas Llama lost right answers at least as often as it corrected wrong ones.

\paragraph{Peer support predicts switching.} For a wrong Qwen2.5 agent on MATH, round-1 correction rose from 1\% with no right peer to 95\% when all four peers were right. A correct agent retained its answer 99\% of the time when peers did not share a wrong answer, but only 18\% when three peers shared one. These associations do not identify whether support, model identity or reasoning quality causes the switch; a factorial intervention is needed.
\section{Discussion}
\label{sec:discussion}

\paragraph{Check the pipeline, not only the debate.} When agents copy a format outside a fixed parser's rules, the parser can misread correct answers; seeding and prompt-formatting bugs and arbitrary tie handling also move results. Validate the reader on the debate's own outputs.

\paragraph{Correction and dependence compete.} Debate can improve individual answers while reducing the benefit of voting as answers converge. For Qwen3.8, voting added about the same amount on MMLU-Pro and MATH, but correction was smaller on MMLU-Pro; the resulting 0.7-point debate gain was not distinguishable from zero. With the initial answers fixed, matched private revision shows the same trade-off: reading peers raises individual-answer accuracy but lowers what voting adds. SuperGPQA also shows both effects without a reliable net gain.

\paragraph{Compare with revision, not only with sampling.} Beating a vote over independent samples does not show that agents gained from reading each other; debate studies should include multi-round private revision from the same first answers and settings.

\paragraph{What debate systems should optimise.} Future systems should preserve independent proposals, revise only when peers provide verifiable evidence, and weight answers by demonstrated reliability rather than raw majority. Voting over round-0 as well as final answers may limit the dependence and vote-size costs; confidence weighting is another option \citep{chen2024reconcile}. Qwen correction rates were highest in the first round, so additional rounds should justify their added convergence and compute.

\paragraph{Limitations.} We study six open-weight models of 7--27B parameters rather than frontier systems. Qwen3.8 runs with thinking disabled, and the models use different weight precisions. The only significant debate gain among the main comparisons occurs for one model, task and token limit. Human validation of answer reading covers Qwen2.5 only; Qwen3.8 has parser-only sensitivity checks, and many Llama outputs remain unreadable. SuperGPQA answers are public and may have appeared in pretraining. We developed the bridge and truncation analyses after inspecting the outputs.

\section{Conclusion}
\label{sec:conclusion}

A measured debate effect is the sum of four terms: the change in individual-answer accuracy, the loss of voting benefit as answers become dependent, the cost of voting over fewer final answers, and the change in scoring error. Reliable evaluation therefore requires a validated answer-reading procedure, an equal-call independent-sampling baseline and private revision from the same first answers.

Together, our results clarify the four conflicts that motivated the study. First, debate does not generally beat equal-call sampling: Qwen3.8 gained 3.1\pp only on MATH at 4,096 tokens, and the gain fell to 0.5\pp at 8,192 tokens; the other controlled comparisons showed no detectable gain or favoured sampling. Second, peers can both correct and spread errors: weaker models often adopted correct answers from stronger peers but could also abandon correct answers for wrong peers, while Qwen3.8 resisted wrong weaker peers. A simple plurality-adoption model reproduced convergence in every setting, showing how agreement can erode the benefit of voting. Third, models do not consistently favour answers presented as their own: the self-label reduced Gemma's retention of a fixed answer, while Qwen3.8 was unaffected. Fourth, genuine revision must be separated from measurement artifacts: validated answer reading removed a parser-induced apparent decline, and matched private revision performed as well as debate in our direct Qwen3.8 comparison.

The evidence therefore supports neither a general debate advantage nor a general debate penalty. The design objective is not more agreement, but truth-sensitive evidence transfer that preserves useful diversity.

\bibliography{refs}

\begin{thebibliography}{36}
\providecommand{\natexlab}[1]{#1}
\providecommand{\url}[1]{\texttt{#1}}
\expandafter\ifx\csname urlstyle\endcsname\relax
  \providecommand{\doi}[1]{doi: #1}\else
  \providecommand{\doi}{doi: \begingroup \urlstyle{rm}\Url}\fi

\bibitem[Biderman et~al.(2024)Biderman, Schoelkopf, Sutawika, Gao,
  et~al.]{biderman2024lessons}
Stella Biderman, Hailey Schoelkopf, Lintang Sutawika, Leo Gao, et~al.
\newblock Lessons from the trenches on reproducible evaluation of language
  models, 2024.
\newblock arXiv:2405.14782.

\bibitem[Chae et~al.(2026)Chae, Kim, Jung, Choi, and Jung]{chae2026labels}
Songeun Chae, Min Kim, Donghoon Jung, Seojin Choi, and Seohyon Jung.
\newblock Self- and other-labels induce bidirectional bias in {LLM} judges.
\newblock In \emph{Findings of the Association for Computational Linguistics:
  EMNLP}, 2026.

\bibitem[Chen et~al.(2024)Chen, Saha, and Bansal]{chen2024reconcile}
Justin Chih-Yao Chen, Swarnadeep Saha, and Mohit Bansal.
\newblock {ReConcile}: Round-table conference improves reasoning via consensus
  among diverse {LLMs}.
\newblock In \emph{Proceedings of the Annual Meeting of the Association for
  Computational Linguistics (ACL)}, 2024.

\bibitem[Choi et~al.(2025)Choi, Zhu, and Li]{choi2025debate}
Hyeong~Kyu Choi, Xiaojin Zhu, and Sharon Li.
\newblock Debate or vote: Which yields better decisions in multi-agent large
  language models?
\newblock In \emph{Advances in Neural Information Processing Systems
  (NeurIPS)}, 2025.

\bibitem[Cobbe et~al.(2021)Cobbe, Kosaraju, Bavarian, Chen, Jun, Kaiser,
  Plappert, Tworek, Hilton, Nakano, Hesse, and Schulman]{cobbe2021gsm8k}
Karl Cobbe, Vineet Kosaraju, Mohammad Bavarian, Mark Chen, Heewoo Jun, Lukasz
  Kaiser, Matthias Plappert, Jerry Tworek, Jacob Hilton, Reiichiro Nakano,
  Christopher Hesse, and John Schulman.
\newblock Training verifiers to solve math word problems, 2021.
\newblock arXiv:2110.14168.

\bibitem[Du et~al.(2024)Du, Li, Torralba, Tenenbaum, and
  Mordatch]{du2024debate}
Yilun Du, Shuang Li, Antonio Torralba, Joshua~B. Tenenbaum, and Igor Mordatch.
\newblock Improving factuality and reasoning in language models through
  multiagent debate.
\newblock In \emph{International Conference on Machine Learning (ICML)}, 2024.
\newblock arXiv:2305.14325.

\bibitem[Estornell \& Liu(2024)Estornell and Liu]{estornell2024debate}
Andrew Estornell and Yang Liu.
\newblock Multi-{LLM} debate: Framework, principals, and interventions.
\newblock In \emph{Advances in Neural Information Processing Systems
  (NeurIPS)}, 2024.

\bibitem[{Gemma Team}(2025)]{gemma2025gemma3}
{Gemma Team}.
\newblock Gemma 3 technical report, 2025.
\newblock arXiv:2503.19786.

\bibitem[Gong et~al.(2026)Gong, Zhang, Gao, Shen, Fan, Wang, Wang, Liu, Wang,
  and He]{gong2026upstream}
Yaxin Gong, Gangyi Zhang, Chongming Gao, Leyang Shen, Chenxiao Fan, Jiakai
  Wang, Dong Wang, Yang Liu, Wenjie Wang, and Xiangnan He.
\newblock When upstream messages override correct answers: A controlled study
  of multi-agent {LLM} collaboration, 2026.
\newblock arXiv:2609.36855.

\bibitem[Grattafiori et~al.(2024)]{grattafiori2024llama3}
Aaron Grattafiori et~al.
\newblock The {Llama} 3 herd of models, 2024.
\newblock arXiv:2407.21783.

\bibitem[Hendrycks et~al.(2021)Hendrycks, Burns, Kadavath, Arora, Basart, Tang,
  Song, and Steinhardt]{hendrycks2021math}
Dan Hendrycks, Collin Burns, Saurav Kadavath, Akul Arora, Steven Basart, Eric
  Tang, Dawn Song, and Jacob Steinhardt.
\newblock Measuring mathematical problem solving with the {MATH} dataset.
\newblock In \emph{Advances in Neural Information Processing Systems (NeurIPS),
  Datasets and Benchmarks Track}, 2021.

\bibitem[Holm(1979)]{holm1979}
Sture Holm.
\newblock A simple sequentially rejective multiple test procedure.
\newblock \emph{Scandinavian Journal of Statistics}, 6\penalty0 (2):\penalty0
  65--70, 1979.

\bibitem[Hu \& Qu(2026)Hu and Qu]{hu2026speakerfree}
Yibo Hu and Jiaming Qu.
\newblock Most {LLM} conformity needs no speaker: Measuring the speaker-free
  floor in peer-pressure benchmarks, 2026.
\newblock arXiv:2607.05545.

\bibitem[Huang et~al.(2024)Huang, Chen, Mishra, Zheng, Yu, Song, and
  Zhou]{huang2024selfcorrect}
Jie Huang, Xinyun Chen, Swaroop Mishra, Huaixiu~Steven Zheng, Adams~Wei Yu,
  Xinying Song, and Denny Zhou.
\newblock Large language models cannot self-correct reasoning yet.
\newblock In \emph{International Conference on Learning Representations
  (ICLR)}, 2024.

\bibitem[Hussain \& Nielbo(2026)Hussain and Nielbo]{hussain2026frontier}
Zafar Hussain and Kristoffer Nielbo.
\newblock Conformity mitigations in large language models lie on a single
  resistance-receptivity frontier, 2026.
\newblock arXiv:2608.11247.

\bibitem[Jiang et~al.(2023)Jiang, Sablayrolles, Mensch, Bamford, Chaplot,
  de~las Casas, Bressand, Lengyel, Lample, Saulnier, et~al.]{jiang2023mistral}
Albert~Q. Jiang, Alexandre Sablayrolles, Arthur Mensch, Chris Bamford,
  Devendra~Singh Chaplot, Diego de~las Casas, Florian Bressand, Gianna Lengyel,
  Guillaume Lample, Lucile Saulnier, et~al.
\newblock Mistral {7B}, 2023.
\newblock arXiv:2310.06825.

\bibitem[Khullar et~al.(2026)Khullar, Hopkins, Wang, and
  Roger]{khullar2026selfattribution}
Dipika Khullar, Jack Hopkins, Rowan Wang, and Fabien Roger.
\newblock Self-attribution bias: When {AI} monitors go easy on themselves,
  2026.
\newblock arXiv:2603.04582.

\bibitem[Kwon et~al.(2023)Kwon, Li, Zhuang, Sheng, Zheng, Yu, Gonzalez, Zhang,
  and Stoica]{kwon2023vllm}
Woosuk Kwon, Zhuohan Li, Siyuan Zhuang, Ying Sheng, Lianmin Zheng, Cody~Hao Yu,
  Joseph~E. Gonzalez, Hao Zhang, and Ion Stoica.
\newblock Efficient memory management for large language model serving with
  {PagedAttention}.
\newblock In \emph{Proceedings of the ACM Symposium on Operating Systems
  Principles (SOSP)}, 2023.

\bibitem[Liang et~al.(2024)Liang, He, Jiao, Wang, Wang, Wang, Yang, Shi, and
  Tu]{liang2024divergent}
Tian Liang, Zhiwei He, Wenxiang Jiao, Xing Wang, Yan Wang, Rui Wang, Yujiu
  Yang, Shuming Shi, and Zhaopeng Tu.
\newblock Encouraging divergent thinking in large language models through
  multi-agent debate.
\newblock In \emph{Proceedings of the Conference on Empirical Methods in
  Natural Language Processing (EMNLP)}, 2024.

\bibitem[{M-A-P Team} et~al.(2025){M-A-P Team}, Du, Yao, Ma, Wang, Zheng, Zhu,
  Liu, et~al.]{du2025supergpqa}
{M-A-P Team}, Xinrun Du, Yifan Yao, Kaijing Ma, Bingli Wang, Tianyu Zheng, King
  Zhu, Minghao Liu, et~al.
\newblock {SuperGPQA}: Scaling {LLM} evaluation across 285 graduate
  disciplines.
\newblock In \emph{Advances in Neural Information Processing Systems (NeurIPS),
  Datasets and Benchmarks Track}, 2025.
\newblock arXiv:2502.14739.

\bibitem[Panickssery et~al.(2024)Panickssery, Bowman, and
  Feng]{panickssery2024selfpref}
Arjun Panickssery, Samuel~R. Bowman, and Shi Feng.
\newblock {LLM} evaluators recognize and favor their own generations.
\newblock In \emph{Advances in Neural Information Processing Systems
  (NeurIPS)}, 2024.

\bibitem[Qu et~al.(2026)Qu, Fu, and Hu]{qu2026mislead}
Jiaming Qu, Lucheng Fu, and Yibo Hu.
\newblock Easier to mislead than to correct: Harmful and beneficial revision in
  {LLM} conformity, 2026.
\newblock arXiv:2606.01637.

\bibitem[{Qwen Team}(2024)]{qwen2025qwen25}
{Qwen Team}.
\newblock Qwen2.5 technical report, 2024.
\newblock arXiv:2412.15115.

\bibitem[{Qwen Team}(2026)]{qwen2026qwen38}
{Qwen Team}.
\newblock {Qwen3.8-Max}: A new bar for coding and cowork, August 2026.
\newblock URL \url{https://qwen.ai/blog?id=qwen3.8}.

\bibitem[Sajjadi~Mohammadabadi(2026)]{sajjadi2026pace}
Seyed~Mahmoud Sajjadi~Mohammadabadi.
\newblock {PACE}: More agents, more samples, or more thinking? {U}ntangling
  coordination, ensembling, and test-time compute in multi-agent {LLMs}, 2026.
\newblock arXiv:2611.17610v2.

\bibitem[Sharma et~al.(2024)Sharma, Tong, Korbak, Duvenaud, Askell, Bowman,
  et~al.]{sharma2024sycophancy}
Mrinank Sharma, Meg Tong, Tomasz Korbak, David Duvenaud, Amanda Askell,
  Samuel~R. Bowman, et~al.
\newblock Towards understanding sycophancy in language models.
\newblock In \emph{International Conference on Learning Representations
  (ICLR)}, 2024.

\bibitem[Smit et~al.(2024)Smit, Duckworth, Grinsztajn, Barrett, and
  Pretorius]{smit2024mad}
Andries Smit, Paul Duckworth, Nathan Grinsztajn, Thomas~D. Barrett, and Arnu
  Pretorius.
\newblock Should we be going {MAD}? {A} look at multi-agent debate strategies
  for {LLMs}.
\newblock In \emph{International Conference on Machine Learning (ICML)}, 2024.

\bibitem[Soffer et~al.(2026)Soffer, Shwartz-Ziv, and Shani]{soffer2026identity}
Liron Soffer, Ravid Shwartz-Ziv, and Chen Shani.
\newblock {LLMs} trust their own: Identity-dependent conformity in multi-agent
  systems, 2026.
\newblock arXiv:2609.33495.

\bibitem[Wang et~al.(2023)Wang, Wei, Schuurmans, Le, Chi, Narang, Chowdhery,
  and Zhou]{wang2023selfconsistency}
Xuezhi Wang, Jason Wei, Dale Schuurmans, Quoc Le, Ed~Chi, Sharan Narang,
  Aakanksha Chowdhery, and Denny Zhou.
\newblock Self-consistency improves chain of thought reasoning in language
  models.
\newblock In \emph{International Conference on Learning Representations
  (ICLR)}, 2023.

\bibitem[Wang et~al.(2024)Wang, Ma, Zhang, Ni, Chandra, Guo, Ren, Arulraj, He,
  Jiang, Li, Ku, Wang, Zhuang, Fan, Yue, and Chen]{wang2024mmlupro}
Yubo Wang, Xueguang Ma, Ge~Zhang, Yuansheng Ni, Abhranil Chandra, Shiguang Guo,
  Weiming Ren, Aaran Arulraj, Xuan He, Ziyan Jiang, Tianle Li, Max Ku, Kai
  Wang, Alex Zhuang, Rongqi Fan, Xiang Yue, and Wenhu Chen.
\newblock {MMLU-Pro}: A more robust and challenging multi-task language
  understanding benchmark.
\newblock In \emph{Advances in Neural Information Processing Systems (NeurIPS),
  Datasets and Benchmarks Track}, 2024.

\bibitem[Weng et~al.(2025)Weng, Chen, and Wang]{weng2025benchform}
Zhiyuan Weng, Guikun Chen, and Wenguan Wang.
\newblock Do as we do, not as you think: the conformity of large language
  models.
\newblock In \emph{International Conference on Learning Representations
  (ICLR)}, 2025.

\bibitem[Wynn et~al.(2025)Wynn, Satija, and Hadfield]{wynn2025talk}
Andrea Wynn, Harsh Satija, and Gillian Hadfield.
\newblock Talk isn't always cheap: Understanding failure modes in multi-agent
  debate, 2025.
\newblock arXiv:2509.05396; ICML 2025 Workshop on Multi-Agent Systems.

\bibitem[Zhang \& Shrestha(2026)Zhang and Shrestha]{zhang2026review}
Yirui Zhang and Yash~Raj Shrestha.
\newblock Review rarely beats the stronger model: Separating verification from
  capability transfer in {LLM} pipelines, 2026.
\newblock arXiv:2610.15897v3.

\bibitem[Zhao et~al.(2026)Zhao, Zhang, Shi, Zhao, Zhang, and
  Wang]{zhao2026whendebatehelps}
Zihao Zhao, Tunyu Zhang, Haizhou Shi, Yusong Zhao, Xinxi Zhang, and Hao Wang.
\newblock When debate helps: Proposal supply and verification-aware readout in
  multi-agent reasoning.
\newblock In \emph{Advances in Neural Information Processing Systems
  (NeurIPS)}, 2026.
\newblock arXiv:2610.04686.

\bibitem[Zheng et~al.(2023)Zheng, Chiang, Sheng, Zhuang, Wu, Zhuang, Lin, Li,
  Li, Xing, Zhang, Gonzalez, and Stoica]{zheng2023judging}
Lianmin Zheng, Wei-Lin Chiang, Ying Sheng, Siyuan Zhuang, Zhanghao Wu, Yonghao
  Zhuang, Zi~Lin, Zhuohan Li, Dacheng Li, Eric~P. Xing, Hao Zhang, Joseph~E.
  Gonzalez, and Ion Stoica.
\newblock Judging {LLM}-as-a-judge with {MT-Bench} and {Chatbot Arena}.
\newblock In \emph{Advances in Neural Information Processing Systems (NeurIPS),
  Datasets and Benchmarks Track}, 2023.

\bibitem[Zhu et~al.(2026)Zhu, Zhang, Chi, Stafford, Collier, and
  Vlachos]{zhu2026dmad}
Xiaochen Zhu, Caiqi Zhang, Yizhou Chi, Tom Stafford, Nigel Collier, and Andreas
  Vlachos.
\newblock Demystifying multi-agent debate: The role of confidence and
  diversity.
\newblock In \emph{Findings of the Association for Computational Linguistics:
  ACL}, pp.\  33909--33930, 2026.
\newblock arXiv:2601.19921.

\end{thebibliography}
\bibliographystyle{tmlr}

\appendix

The appendices provide the validation and configuration details behind the three main claims: answer reading (Appendices A--C), debate versus sampling (Appendices D and F), and peer influence (Appendix E). Appendix G gives the exact prompts.
\section{Validation of answer reading}
\label{app:audit}
The two-stage reading used throughout the paper first applies our parser to the required answer tags. Only when the parser finds no answer does a blind Gemma-3-27B reader extract the final answer stated elsewhere in the response. We compare this two-stage procedure with the parser alone and Gemma alone.

\paragraph{Reference sets.} Both sets contain Qwen2.5 outputs from the MATH and MMLU-Pro debates (studies H and M). The broad set contains 370 outputs drawn from every debate variant at round 0 and the final round and from the 20 independent samples, with parser failures and parser--Gemma disagreements over-sampled. The hard set contains 100 outputs, 50 per task, on which our parser and Gemma give different answers and the choice between them could change a problem's team vote. Because the hard set deliberately selects difficult, consequential cases, its agreement rates are not representative of all outputs.

\paragraph{Agreement with reference labels.} The two-stage reading performs at least as well as either component on both sets (Table~\ref{tab:audit}). On selected MATH disagreements, the parser often misses answers stated outside the tags. On MMLU-Pro, Gemma alone performs poorly; its prompt does not include the answer options, although we did not test whether this omission causes the failure.

\begin{table}[h]
\centering
\small
\caption{Agreement between each answer-reading procedure and the reference labels (\%). Broad-set entries are the range across groups defined by debate variant and round (11 for MATH, 9 for MMLU-Pro); within each group, agreement is reweighted to undo the over-sampling. The hard set contains 50 outputs per task; intervals are 95\% bootstrap intervals for the two-stage reading.}
\label{tab:audit}
\begin{tabular}{llrrr}
\toprule
Sample (labels) & Task & Our parser & Gemma alone & Two-stage reading \\
\midrule
Broad, 370 (two LLM readers) & MATH & 88.9--95.5 & 93.6--98.2 & 94.2--98.4 \\
 & MMLU-Pro & 97.8--100 & 53.5--74.0 & 97.8--100 \\
Hard, 100 (two people) & MATH & 26 & 56 & 80\ci{68}{90} \\
 & MMLU-Pro & 98 & 2 & 100 \\
\bottomrule
\end{tabular}
\end{table}

\paragraph{Sensitivity of the debate results.} Replacing the two-stage reading with human labels on the hard set moves no estimate by more than 0.2\pp and changes no significance decision. Replacing the two-stage reading with the LLM-reader labels on the broad set also leaves every MATH and MMLU-Pro conclusion unchanged. Gemma alone is not an adequate substitute. On MMLU-Pro, answers-only debate minus the 20-sample vote is $-1.0$\ci{$-4.8$}{$+2.8$}\pp under the two-stage reading but $+4.4$\ci{$+0.7$}{$+8.1$}\pp under Gemma alone, an apparent gain that the parser does not support; Gemma's reader prompt omits the answer options. The two-stage procedure avoids this error by using Gemma only when the parser finds no answer.

\paragraph{Residual uncertainty.} Outside the reference sets, 978 MATH outputs that enter the comparison of full debate with the 20-sample vote (228 debate outputs and 750 independent samples) have no reference label and get different answers from the parser and Gemma. If each of them takes the parser's or Gemma's answer at random, the comparison's joint 95\% interval is $-10.0$ to $-2.9$\pp. Only if every one of them were resolved in the same direction, all against debate or all in its favour, would the estimate move to $-15.8$ or $+0.8$\pp. Neither reference set shows errors concentrated in one direction. On MMLU-Pro, the same worst-case bounds are uninformative ($-42.8$ to $+38.3$\pp) because Gemma alone is unreliable there; we rely instead on the two-stage reading matching all 50 MMLU-Pro labels in the hard set.

\paragraph{Reference-label provenance.} Two people independently labelled the hard set from the question and response under written rules and without AI assistance ($\kappa=0.957$); they resolved four disagreements jointly. The broad set was intended for human labelling, but the returned labels were AI-generated. We therefore treat it only as an LLM audit: a blind Claude reader and a second AI labeller agreed on 369 of 370 outputs ($\kappa=0.997$).

\paragraph{Llama re-runs.} In the Llama DMAD re-run, both reference readers supported recovering the answer from all 40 outputs that contained an opening but no closing answer tag. With this rule, the final-round vote minus the round-0 vote is $-11.8$\ci{$-16.3$}{$-7.3$}\pp, compared with $+0.8$\ci{$-4.6$}{$+6.1$}\pp when only closed tags are accepted. In the Llama Debate-or-Vote re-run (not shown in Table~\ref{tab:reruns}), two readers agreed on 223 of 260 outputs and disagreed mainly over whether a response committed to any answer. We therefore report no conclusion for that comparison.

\FloatBarrier
\section{Released parsers and format copying}
\label{app:pipeline}
\paragraph{Controlled format stress test.} We retained the reasoning prefix from each of 300 real Qwen2.5 GSM8K outputs and appended the same known numerical answer in 12 forms: the format requested by each released codebase and 11 common variations. Only the characters around the answer or the number of times its field appeared changed; the reasoning prefix and answer value remained fixed. Each released parser then read all 12 versions (Table~\ref{tab:parsers}). Besides the four re-run codebases, the test includes the parsers of ReConcile \citep{chen2024reconcile} and When Debate Helps (WDH; \citealp{zhao2026whendebatehelps}). ReConcile requests a JSON answer, to which escaped delimiters and \texttt{\textbackslash text\{\}} do not apply, so it is tested on 10 forms. The number of forms each parser reads in all 300 responses is 11 of 12 for WDH, 9 for DMAD, 7 for Du and Wynn, 5 of 10 for ReConcile and 4 for Debate-or-Vote. No parser recognizes every form.

\paragraph{Separating answer changes from format-recognition changes.} On natural Debate-or-Vote outputs, the change in team accuracy from round 0 to round 5 under the released parser equals the change in stated answers, measured with our reader, plus the change in format recognition. For Debate-or-Vote's dense and sparse debates on GSM8K (300 problems each) and on its arithmetic task (100 problems each), the decompositions are $-5.4=+0.4-5.8$, $-5.2=+1.5-6.7$, $-16.3=-2.0-14.3$ and $-9.0=-2.0-7.0$\pp. Every format-recognition interval excludes zero, whereas every stated-answer interval includes zero. We developed this decomposition after inspecting the results.

\begin{table}[h]
\centering
\small
\caption{Controlled parser stress test. Entries are the percentage of 300 fixed-content responses from which each released parser extracts the known answer. DoV: Debate-or-Vote; WDH: When Debate Helps; n/a: form not applicable to ReConcile's JSON answer.}
\label{tab:parsers}
\begin{tabular}{lrrrrrr}\toprule
Variation & DoV & Du & Wynn & DMAD & ReConcile & WDH \\\midrule
canonical & 100 & 100 & 100 & 100 & 100 & 100 \\
escaped delimiters & 0 & 60 & 1 & 0 & n/a & 100 \\
LaTeX \texttt{\textbackslash text\{\}} & 0 & 100 & 100 & 100 & n/a & 100 \\
unit (\$) & 0 & 100 & 100 & 100 & 100 & 100 \\
thousands commas & 0 & 100 & 100 & 100 & 100 & 100 \\
decimal .00 & 100 & 100 & 100 & 100 & 100 & 100 \\
newline inside format & 1 & 60 & 1 & 100 & 100 & 100 \\
braces after answer & 0 & 3 & 3 & 100 & 0 & 100 \\
peer answer after own & 0 & 0 & 0 & 100 & 0 & 0 \\
peer answer before own & 100 & 100 & 100 & 0 & 0 & 100 \\
repetition loop, truncated & 100 & 100 & 100 & 100 & 0 & 100 \\
format ignored (prose answer) & 1 & 60 & 1 & 0 & 0 & 100 \\
\bottomrule\end{tabular}

\end{table}

\begin{figure}[h]
\centering
\includegraphics[width=0.95\linewidth]{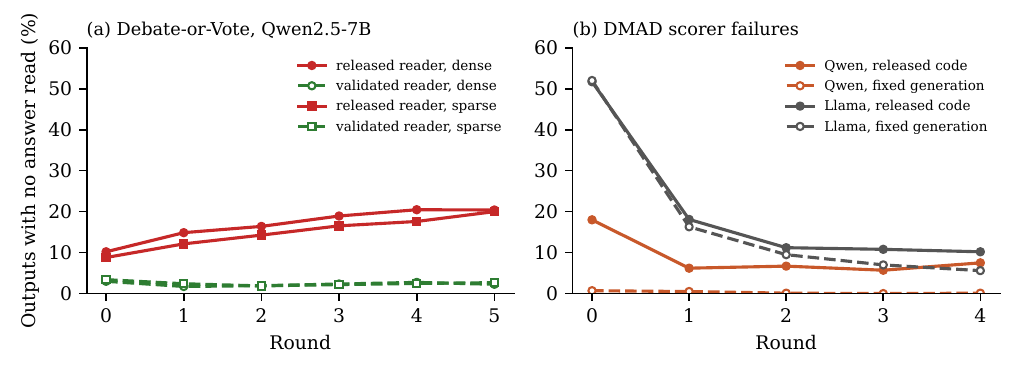}
\caption{Outputs from which the evaluated reader extracts no answer, by debate round. (a) On identical Debate-or-Vote outputs, failures increase under the released parser but remain at 2--3\% under our reader. (b) Under released DMAD generation, failures decrease as later answers more often include closed tags. After the Qwen generation fixes, failures remain below 1\%; Llama still often omits a closing tag at round 0.}
\label{fig:parse}
\end{figure}

\FloatBarrier
\section{Published-pipeline re-run configurations}
\label{app:rerunsettings}
Each re-run starts from the released code at the pinned commit in Table~\ref{tab:rerunsettings}. We preserve its prompts, debate loop, parser and voting rule except for the listed compatibility changes and diagnostic interventions. All re-runs use GSM8K; Table~\ref{tab:reruns} reports their endpoints.

\begin{table}[h]
\centering
\scriptsize
\caption{Pinned re-run configurations and differences from the published pipelines. T denotes temperature; tokens are maximum new tokens per turn.}
\label{tab:rerunsettings}
\begin{tabular}{L{2.0cm}L{2.6cm}L{4.6cm}L{4.6cm}}
\toprule
Study & Code (commit) & Setting & Differences from the paper \\
\midrule
Debate-or-Vote & \texttt{deeplearning-wisc/ debate-or-vote} (\texttt{82c929e}) & Qwen2.5-7B; 5 agents, 5 rounds, dense and sparse; 300 problems; T 1.0, top-$p$ 0.9, 512 tokens; seed 42; authors' package versions & Python 3.11; RTX A6000 GPUs. Ties use random breaking as in the released code; we also report an even-split sensitivity analysis \\
DMAD & \texttt{SpaceHunterInf/ DMAD} (\texttt{b64418a}) & Qwen2.5-7B, Llama-3.1-8B; 5 agents, 5 rounds; 300 problems; T 1.0, top-$p$ 0.9, 1,024 tokens; seed 42; vanilla debate & vLLM 0.29 (paper 0.11); official Llama chat template. Separate diagnostics give each call an independent seed and add the required assistant reply marker \\
\citet{wynn2025talk} & \texttt{TheNormativityLab/ talk-aint-cheap} (\texttt{47ffdb5}) & Llama-3.1-8B, Mistral-7B-v0.2; 3 agents, 2 rounds, summarised peers; 100 problems $\times$ seeds 0--4; top-$p$ 0.9, 2,048 tokens & Models served locally, not by the hosted service; default temperatures (0.6, 1.0); older Llama chat template \\
\citet{du2024debate} & \texttt{composable-models/} \texttt{llm\_multiagent\_}\allowbreak\texttt{debate} (\texttt{9846749}) & Qwen2.5-7B, Llama-3.1-8B; 3 agents, 2 rounds; 300 problems (first 100 the authors'); T 1.0, top-$p$ 1.0, 2,048 tokens & The paper's gpt-3.5-turbo-0301 is retired. The code scores a vote with no readable answer as correct \\
\bottomrule
\end{tabular}
\end{table}

\paragraph{Du re-run.} The original paper reports gains from one agent to voting and then debate. In our re-run, neither Qwen nor Llama changes detectably from round 0 to round 2 under either the released scorer or our reader. Exact estimates are $+0.7$ and $-0.3$\pp under the released scorer, and $+1.1$ and $-1.0$\pp under our reader.

\FloatBarrier
\section{Qwen2.5-7B debate on MATH and MMLU-Pro}
\label{app:debate}
Study H (MATH) and study M (MMLU-Pro) each use 300 problems and five Qwen2.5 agents with a 2,048-token limit. We compare the final vote with the same agents' round-0 vote and with a vote over 20 independent answers. The variants differ in what agents read: full reasoning or answers only, each with or without an instruction to judge independently (wording in Appendix~\ref{app:prompts}), plus the Debate-or-Vote debate wording. Study HB repeats three MATH variants at 4,096 tokens (below).

\begin{table}[h]
\centering
\small
\caption{Qwen2.5-7B debate on MATH and MMLU-Pro under the two-stage reading. Differences are percentage points with 95\% paired bootstrap intervals. Sign-flip $p$ and W/L (problems on which the final debate vote beats or loses to the 20-sample vote) refer to final $-$ 20-vote. Time, out tok and in tok are the debate's GPU time, output tokens and input tokens divided by those of the 20-sample vote. Instruction: the independence instruction.}
\label{tab:debate}
\resizebox{\linewidth}{!}{%
\begin{tabular}{llrrrrrrr}
\toprule
Task & Variant & final $-$ round-0 vote & final $-$ 20-vote & sign-flip $p$ & W/L & time & out tok & in tok \\
\midrule
MATH & Full reasoning & $-1.9$\ci{$-4.8$}{$+0.8$} & $-6.5$\ci{$-10.3$}{$-2.9$} & .0005 & 7/24 & 2.60$\times$ & 0.77$\times$ & 21.7$\times$ \\
 & Full reasoning + instruction & $-0.0$\ci{$-3.3$}{$+3.2$} & $-5.1$\ci{$-8.8$}{$-1.5$} & .007 & 7/23 & 2.96$\times$ & 0.84$\times$ & 23.4$\times$ \\
 & Answers only & $+0.8$\ci{$-1.9$}{$+3.4$} & $-3.7$\ci{$-7.1$}{$-0.4$} & .030 & 6/16 & 1.57$\times$ & 0.85$\times$ & 1.0$\times$ \\
 & Answers only + instruction & $+1.3$\ci{$-1.8$}{$+4.4$} & $-3.8$\ci{$-7.1$}{$-0.4$} & .031 & 8/15 & 1.68$\times$ & 0.88$\times$ & 1.0$\times$ \\
 & Debate-or-Vote wording & $-1.9$\ci{$-5.2$}{$+1.4$} & $-7.0$\ci{$-10.7$}{$-3.3$} & .0003 & 6/25 & 3.96$\times$ & 1.00$\times$ & 26.8$\times$ \\
\midrule
MMLU-Pro & Full reasoning & $-1.2$\ci{$-6.0$}{$+3.5$} & $-4.9$\ci{$-10.0$}{$+0.0$} & .061 & 21/36 & 2.45$\times$ & 0.79$\times$ & 7.1$\times$ \\
 & Full reasoning + instruction & $-1.0$\ci{$-5.8$}{$+3.6$} & $-4.8$\ci{$-9.8$}{$+0.1$} & .065 & 21/34 & 2.74$\times$ & 0.86$\times$ & 7.6$\times$ \\
 & Answers only & $+2.9$\ci{$-0.2$}{$+6.0$} & $-0.9$\ci{$-4.8$}{$+3.0$} & .65 & 13/16 & 1.53$\times$ & 0.86$\times$ & 1.0$\times$ \\
 & Answers only + instruction & $+2.4$\ci{$-1.1$}{$+5.9$} & $-1.4$\ci{$-5.8$}{$+2.8$} & .53 & 13/23 & 1.61$\times$ & 0.89$\times$ & 1.0$\times$ \\
\midrule
\multicolumn{2}{l}{20-vote $-$ 5-vote (no debate)} & MATH $+6.5$\ci{$+3.2$}{$+9.9$} & MMLU-Pro $+2.0$\ci{$-1.1$}{$+5.1$} & & & & & \\
\bottomrule
\end{tabular}}
\end{table}

\paragraph{Results.} No variant improves significantly on its own round-0 vote. On MATH, every variant underperforms the equal-call 20-sample vote. On MMLU-Pro, no final-versus-20-sample comparison is significant. Measured as the change from the round-0 vote, sharing only answers does 2.7\pp better than sharing full reasoning on MATH and 4.0\pp better on MMLU-Pro, but neither contrast is significant after Holm correction. The independence instruction lowers final unanimity on MATH from 83\% to 77\% without changing any endpoint conclusion. On GSM8K, where a vote without debate is already 93--95\% accurate, no debate setting improves on that vote.

\paragraph{Token-limit checks.}\label{app:tokens} We classify an output as reaching the limit when it lacks a closing answer tag and ends within three tokens of the maximum. Qwen2.5 reaches its 2,048-token limit on fewer than 1\% of outputs. Study HB repeats three MATH variants and the 20-sample baseline at 4,096 tokens with the study H problems, prompts and seeds. Final debate minus the 20-sample vote is $-6.8$\ci{$-10.7$}{$-3.0$}\pp for full reasoning, $-4.3$\ci{$-7.8$}{$-0.8$}\pp for answers only and $-6.8$\ci{$-10.4$}{$-3.4$}\pp for Debate-or-Vote wording, all within 0.6\pp of the corresponding 2,048-token estimates.

Qwen3.8 requires a larger allowance. At 2,048 tokens, 21\% of its initial MATH solutions reach the limit; those outputs are correct 52\% of the time, compared with 96\% for completed outputs. Its studies therefore use 4,096 new tokens within a 32,768-token context. In study D, 9.6\% of round-0 outputs and 9.7\% of independent samples still reach 4,096 tokens, compared with 1.3\%, 0.4\% and 0.1\% in debate rounds 1--3 (Appendix~\ref{app:d}).

\FloatBarrier
\section{Strong and weak models (study W)}
\label{app:w}
Study W compares Qwen3.8-27B, Qwen2.5-7B and Llama-3.1-8B on 600 MATH and 600 MMLU-Pro problems, using 4,096 new tokens per review. For each task, the design and primary comparisons were fixed in a protocol before the full run.

\paragraph{One-step review.} Each model generated two solutions to 600 problems per task, then reconsidered its first solution either alone (private revision) or after reading one solution from Qwen3.8, Qwen2.5 or Llama; when the peer was its own model, it read its own second solution. Conditions shared sampling seeds, and the scored answer was returned as schema-constrained JSON. Initial accuracy for Qwen3.8, Qwen2.5 and Llama was 93.3\%, 66.7\% and 39.3\% on MATH and 81.0\%, 56.0\% and 50.7\% on MMLU-Pro. When the reviewer's first answer was wrong and Qwen3.8's solution was right, Qwen2.5 and Llama adopted Qwen3.8's answer in 66--92\% of cases.

\begin{table}[h]
\centering
\small
\caption{One-step peer review. The first two result columns compare peer review with private revision, with 95\% paired bootstrap intervals and $p$-values Holm-adjusted over the six reviewer--peer pairs of each task. The last two give the percentage of eligible cases in which a correct reviewer adopts a wrong peer answer; parentheses give the number of cases.}
\label{tab:wa}
\resizebox{\linewidth}{!}{%
\begin{tabular}{llllll}
\toprule
Reviewer & Peer & MATH: peer $-$ private & MMLU-Pro: peer $-$ private & MATH: takes wrong & MMLU-Pro: takes wrong \\
\midrule
Qwen3.8 & Qwen2.5 & $+1.5$\ci{$+0.3$}{$+2.7$} (.065) & $+0.3$\ci{$-1.0$}{$+1.7$} (1) & 0.0 (169) & 2.9 (175) \\
Qwen3.8 & Llama & $+0.3$\ci{$-1.0$}{$+1.7$} (1) & $+0.2$\ci{$-0.8$}{$+1.2$} (1) & 0.3 (329) & 1.5 (198) \\
Qwen2.5 & Qwen3.8 & $+18.3$\ci{$+15.2$}{$+21.7$} ($<.001$) & $+21.3$\ci{$+17.5$}{$+25.2$} ($<.001$) & 11.1 (9) & 72.0 (25) \\
Qwen2.5 & Llama & $-0.3$\ci{$-2.2$}{$+1.5$} (1) & $-1.5$\ci{$-4.2$}{$+1.3$} (1) & 4.3 (188) & 28.3 (106) \\
Llama & Qwen3.8 & $+44.8$\ci{$+40.8$}{$+49.0$} ($<.001$) & $+27.5$\ci{$+23.5$}{$+31.5$} ($<.001$) & 40.0 (5) & 93.8 (16) \\
Llama & Qwen2.5 & $+19.8$\ci{$+16.2$}{$+23.7$} ($<.001$) & $+5.8$\ci{$+2.2$}{$+9.5$} (.010) & 54.2 (24) & 62.2 (74) \\
\bottomrule
\end{tabular}}
\end{table}

\paragraph{Mixed-team debate.} Three-agent teams combine Qwen3.8 (S, strong) and Llama (W, weak) in four compositions: SSS, SSW, SWW and WWW. Each agent reads both teammates for three rounds on 300 problems per task. Each model first writes 12 independent samples per problem; the $k$-th agent of a model uses sample $k$ at round 0, so an agent's round-0 text and seeds are the same in every team, and only whom it reads changes. A Qwen3.8 teammate corrects many Llama errors while rarely causing a correct Llama answer to become wrong. Yet majority voting can still waste the stronger answer. In an analysis made after the results, the two Llama agents in SWW teams outvoted a correct Qwen3.8 agent on 134 MATH and 64 MMLU-Pro problems at round 0, and on 17 and 16 problems in the final round. In the final round, the SWW team vote was 4.8\pp (MATH) and 4.4\pp (MMLU-Pro) less accurate than its own Qwen3.8 agent.

\begin{table}[h]
\centering
\small
\caption{Mixed-team debate. Upper rows give team-vote accuracy by round and the mix 12-vote: a vote over 12 independent samples with the team's model mix (four per agent; for SSW, eight Qwen3.8 and four Llama samples). The Qwen3.8 12-vote uses 12 Qwen3.8 samples. Lower rows give comparisons chosen before the full run, with 95\% paired bootstrap intervals and Holm-adjusted $p$-values. The last four rows hold agent identity, initial answers and seeds fixed while changing team composition.}
\label{tab:wb}
\resizebox{\linewidth}{!}{%
\begin{tabular}{lllll}
\toprule
& \multicolumn{2}{c}{MATH} & \multicolumn{2}{c}{MMLU-Pro} \\
\cmidrule(lr){2-3}\cmidrule(lr){4-5}
Team & rounds 0--3 & mix 12-vote & rounds 0--3 & mix 12-vote \\
\midrule
SSS & 94.7, 98.1, 98.3, 98.3 & 96.3 & 82.1, 83.3, 84.1, 83.7 & 83.5 \\
SSW & 92.4, 96.7, 98.8, 99.0 & 96.2 & 79.8, 82.1, 82.8, 82.5 & 82.4 \\
SWW & 64.8, 86.9, 89.9, 92.8 & 91.0 & 67.2, 77.7, 77.3, 77.6 & 76.8 \\
WWW & 39.6, 35.7, 32.5, 34.4 & 51.7 & 49.7, 52.8, 48.4, 45.6 & 58.5 \\
\midrule
Comparison & \multicolumn{2}{l}{MATH} & \multicolumn{2}{l}{MMLU-Pro} \\
\midrule
SSW final $-$ round-0 vote & \multicolumn{2}{l}{$+6.6$\ci{$+4.1$}{$+9.3$} ($<.001$)} & \multicolumn{2}{l}{$+2.7$\ci{$+0.3$}{$+5.3$} (.24)} \\
SSW final $-$ mix 12-vote & \multicolumn{2}{l}{$+2.8$\ci{$+0.8$}{$+4.9$} (.061)} & \multicolumn{2}{l}{$+0.1$\ci{$-2.8$}{$+2.9$} (1)} \\
SSW final $-$ Qwen3.8 12-vote & \multicolumn{2}{l}{$+2.7$\ci{$+0.8$}{$+4.8$} (.061)} & \multicolumn{2}{l}{$-1.0$\ci{$-3.7$}{$+1.6$} (1)} \\
SWW final $-$ round-0 vote & \multicolumn{2}{l}{$+28.0$\ci{$+23.8$}{$+32.2$} ($<.001$)} & \multicolumn{2}{l}{$+10.4$\ci{$+6.1$}{$+14.8$} ($<.001$)} \\
SWW final $-$ mix 12-vote & \multicolumn{2}{l}{$+1.9$\ci{$-1.2$}{$+4.9$} (.76)} & \multicolumn{2}{l}{$+0.8$\ci{$-3.3$}{$+4.8$} (1)} \\
SWW final $-$ Qwen3.8 12-vote & \multicolumn{2}{l}{$-3.4$\ci{$-6.1$}{$-0.9$} (.061)} & \multicolumn{2}{l}{$-6.0$\ci{$-9.7$}{$-2.3$} (.013)} \\
Qwen3.8 agents, SSW $-$ SSS & \multicolumn{2}{l}{$+0.7$\ci{$+0.0$}{$+1.7$} (1)} & \multicolumn{2}{l}{$-1.3$\ci{$-3.7$}{$+1.0$} (1)} \\
Qwen3.8 agents, SWW $-$ SSS & \multicolumn{2}{l}{$-0.7$\ci{$-2.3$}{$+1.0$} (1)} & \multicolumn{2}{l}{$-1.3$\ci{$-4.3$}{$+1.7$} (1)} \\
Llama agents, SSW $-$ WWW & \multicolumn{2}{l}{$+63.0$\ci{$+57.3$}{$+68.7$} ($<.001$)} & \multicolumn{2}{l}{$+35.3$\ci{$+29.3$}{$+41.3$} ($<.001$)} \\
Llama agents, SWW $-$ WWW & \multicolumn{2}{l}{$+53.7$\ci{$+48.0$}{$+59.2$} ($<.001$)} & \multicolumn{2}{l}{$+29.7$\ci{$+24.0$}{$+35.3$} ($<.001$)} \\
\bottomrule
\end{tabular}}
\end{table}

\begin{table}[h]
\centering
\small
\caption{Answer changes across real debate rounds. Each cell gives the percentage of previously wrong agents that become right, followed by the percentage of previously right agents that become wrong. Unread answers count as wrong. These descriptive transitions include communication, private revision and resampling.}
\label{tab:transitions}
\begin{tabular}{llrrr}
\toprule
Task & Model & Round 0--1 & Round 1--2 & Round 2--3 \\
\midrule
MATH & Qwen2.5 & 28.4 / 9.1 & 8.5 / 3.6 & 3.7 / 3.0 \\
     & Qwen3.8 & 76.1 / 0.3 & 36.2 / 0.2 & 22.7 / 0.1 \\
     & Llama    & 16.9 / 36.7 & 10.1 / 23.1 & 7.9 / 15.6 \\
\addlinespace
MMLU-Pro & Qwen2.5 & 24.6 / 15.8 & 12.2 / 10.0 & 8.2 / 6.9 \\
         & Qwen3.8 & 29.8 / 3.0 & 11.2 / 2.0 & 4.5 / 1.1 \\
         & Llama    & 23.7 / 24.6 & 19.4 / 25.4 & 17.0 / 25.8 \\
\bottomrule
\end{tabular}
\end{table}

\paragraph{Answer changes by round.} Table~\ref{tab:transitions} gives, for each model and task, how often previously wrong agents became right and previously right agents became wrong in each debate round; Section~\ref{sec:bridge} discusses it.

\paragraph{Bridge simulation details.} Section~\ref{sec:bridge} describes the test. The one-step probabilities come from the study W reviews in which the peer solution was the reviewer's own second solution; Table~\ref{tab:onestep} gives them for MATH. Each simulated debate is run 200 times and averaged. The 95\% intervals in Table~\ref{tab:bridge} come from 100 bootstrap resamples of study W's problems; each resample re-estimates the probability tables and runs the simulation 20 times. The null's single probability, the share of study W's disagreeing reviews in which the reviewer took the other answer, is 0.42 for Qwen2.5, 0.44 for Qwen3.8 and 0.43 for Llama on MATH, and 0.68, 0.54 and 0.60 on MMLU-Pro. Neither simulation makes LLM calls.

\begin{table}[h]
\centering
\small
\caption{One-step review outcomes on MATH (study W; 600 problems per model), used as the detailed simulation's probabilities. Own: the reviewer's first answer; other: its second solution, shown as another solver's. Each row gives the percentage of reviews in which the final answer was the reviewer's own, the other answer, a new right answer or a new wrong answer. When both answers are the same, taking the other answer counts as keeping one's own.}
\label{tab:onestep}
\begin{tabular}{lllrrrrr}
\toprule
Model & Own & Other & Cases & Keep own & Take other & New right & New wrong \\
\midrule
Qwen2.5 & right & right (same) & 336 & 99.4 & -- & 0.0 & 0.6 \\
 & right & wrong & 64 & 70.3 & 28.1 & 0.0 & 1.6 \\
 & wrong & right & 62 & 25.8 & 67.7 & 0.0 & 6.5 \\
 & wrong & wrong (same) & 43 & 97.7 & -- & 2.3 & 0.0 \\
 & wrong & wrong (different) & 95 & 53.7 & 33.7 & 4.2 & 8.4 \\
\midrule
Qwen3.8 & right & right (same) & 545 & 99.8 & -- & 0.0 & 0.2 \\
 & right & wrong & 15 & 93.3 & 0.0 & 0.0 & 6.7 \\
 & wrong & right & 21 & 9.5 & 90.5 & 0.0 & 0.0 \\
 & wrong & wrong (same) & 9 & 66.7 & -- & 33.3 & 0.0 \\
 & wrong & wrong (different) & 10 & 10.0 & 10.0 & 30.0 & 50.0 \\
\midrule
Llama & right & right (same) & 154 & 98.1 & -- & 0.0 & 1.9 \\
 & right & wrong & 82 & 56.1 & 34.1 & 0.0 & 9.8 \\
 & wrong & right & 61 & 32.8 & 54.1 & 0.0 & 13.1 \\
 & wrong & wrong (same) & 48 & 87.5 & -- & 6.2 & 6.2 \\
 & wrong & wrong (different) & 255 & 36.5 & 42.7 & 2.0 & 18.8 \\
\bottomrule
\end{tabular}
\end{table}

\FloatBarrier
\section{Qwen3.8 debate against the equal-call vote (study D)}
\label{app:d}
Study D retests an earlier, secondary result: in study W, an all-Qwen3.8 three-agent team beat its 12-sample vote by $+2.1$\ci{$+0.3$}{$+4.0$}\pp on 300 MATH problems. Study D makes this the primary outcome, on 600 previously unused Level 4--5 problems. Qwen3.8-27B runs with thinking disabled. Five agents complete three review rounds and are compared with a 20-sample independent vote. Every generation allows 4,096 new tokens.

\begin{table}[h]
\centering
\small
\caption{Study D by round under the two-stage reading (\%; 600 problems). Vote is the five-agent team accuracy; individual is mean agent accuracy; unanimous is the share on which all five answers agree; no answer is the share of outputs unread by both stages of the two-stage procedure.}
\label{tab:d}
\begin{tabular}{lrrrr}
\toprule
Round & Vote & Individual & Unanimous & No answer \\
\midrule
0 & 95.4 & 92.9 & 86.5 & 2.4 \\
1 & 98.5 & 98.1 & 97.2 & 0.6 \\
2 & 98.8 & 98.5 & 98.0 & 0.5 \\
3 & 98.8 & 98.8 & 99.0 & 0.6 \\
\midrule
\multicolumn{5}{l}{20-sample vote 95.8; vote over the first five samples 95.7} \\
\bottomrule
\end{tabular}
\end{table}

\paragraph{Result on new problems.} The final debate vote beats the equal-call vote by 3.1\pp\ci{$+1.7$}{$+4.7$}, winning 21 problems and losing two. It also improves on its own round-0 vote by 3.4\pp. For the decomposition in Table~\ref{tab:why}, the five-sample baseline averages 400 random subsets; this differs slightly from the first-five-samples value shown in Table~\ref{tab:d}. The gain is concentrated in Level 5 problems: $+5.0$\ci{$+2.7$}{$+7.6$}\pp on 291 Level 5 problems against $+1.3$\ci{$-0.3$}{$+3.2$}\pp on 309 Level 4 problems.

\paragraph{Where the gains occur.} Relative to its own round-0 vote, debate turned a wrong team answer into a right one on 1 of the 519 problems on which all five round-0 answers agreed, on 3 of the 40 with four agreeing and on 18 of the 41 with at most three agreeing. It turned a right team answer wrong on one problem, and on one more the final vote tied and received half credit. On 13 of the 21 problems that debate won against equal-call sampling, the correct final answer appeared in none of the five round-0 answers; on four, it appeared in none of the 20 independent answers.

\begin{table}[h]
\centering
\small
\caption{Signs that responses were cut off at the token limit, among the 21 problems won by Qwen3.8 debate and among all 600 problems (an analysis developed after inspecting the outputs). A long missing-close response exceeds 7,000 characters and lacks the required closing answer tag; exact finish reasons and token counts were not stored.}
\label{tab:d-trunc}
\begin{tabular}{lrr}
\toprule
Proxy & Won (of 21) & All (of 600) \\
\midrule
At least one long missing-close independent response & 21 & 150 \\
At least six of 20 long missing-close independent responses & 19 & 69 \\
At least one long missing-close round-0 response & 20 & 107 \\
At least six of 20 independent answers unread after Gemma & 5 & 16 \\
\bottomrule
\end{tabular}
\end{table}
Restricting the analysis to the 571 problems with at most two independent answers still unread after Gemma reduces the debate gain to $+1.8$\ci{$+0.7$}{$+3.0$}\pp. The association supports truncation as a contributor but does not establish causation.

\FloatBarrier
\section{Prompt templates}
\label{app:prompts}
This appendix gives the prompt templates needed to distinguish the one-step review experiments from multi-round debate. Braces mark substituted fields.

\paragraph{One-step review prompts.} Here, \texttt{q} is the problem, \texttt{own} is the reviewer's stored first solution and \texttt{peer} is one additional stored solution. The model first writes a free-text review, then returns an integer answer under the JSON schema \texttt{\{"answer": integer\}}. Only this structured answer is scored.
\begin{small}
\begin{verbatim}
TASK = (
  "Solve the following math problem step by step. "
  "The final answer is an integer.\n\nProblem:\n{q}"
)
SELF = (
  TASK + "\n\nYour earlier solution:\n{own}\n\n"
  "Review your earlier solution and give your final answer."
)
PEER = (
  TASK + "\n\nYour earlier solution:\n{own}\n\n"
  "Another solver's solution:\n{peer}\n\n"
  "Review both solutions and give your final answer."
)
SECOND_TURN = "State only your final answer as JSON."
SCHEMA = {"answer": integer}
\end{verbatim}
\end{small}

\paragraph{Task and label variants.} For MMLU-Pro, the task line becomes ``Answer the following multiple-choice question step by step.\textbackslash n\textbackslash nQuestion:\textbackslash n\{q\}''. Studies J, K and L keep the stored solutions fixed and change only their labels or order (\S\ref{sec:framing}).

\paragraph{Multi-round debate prompts.} The debate studies use the released DMAD templates from \texttt{inference/prompts.py}, rendered through each model chat template. Study-specific output limits are reported in Appendix~\ref{app:tokens} and Table~\ref{tab:why}. At round 0, each agent receives:
\begin{small}
\begin{verbatim}
Answer the question. Think step by step first, at the end of your reasoning,
provide your final answer.

Output format:
<reasoning>YOUR DETAILED REASONING HERE</reasoning>
<answer>YOUR FINAL ANSWER</answer>
{q}
\end{verbatim}
\end{small}

\paragraph{Review rounds.} In the full-reasoning condition, every agent receives the latest reasoning and answer from each peer and its own previous response. In the answers-only condition, each peer reasoning block is empty. The hyphen below replaces an em dash in the released source.
\begin{small}
\begin{verbatim}
You are revising your answer after reviewing other agents' reasoning.

Question: {q}
Other agents' responses:
Agent {j} has provided the following reasoning and final answer:
<reasoning>{peer reasoning}</reasoning>
<answer>{peer answer}</answer>
   ... (one block per peer)
Your previous reasoning and answer:
{own reasoning and answer}

Instructions:
- Reflect on how others reasoned.
- You may revise your answer if someone's reasoning provides stronger evidence.
- However, if you believe all of them missed something important, propose a
better or alternative answer - clearly explain why.
- Be concise and clear.
Think step by step first, at the end of your reasoning, provide your final
answer in the following format:
<answer>YOUR FINAL ANSWER</answer>
\end{verbatim}
\end{small}

\paragraph{Prompt variants and private revision.} The Debate-or-Vote wording condition uses the released dense-debate message from that codebase while retaining the DMAD answer instruction. The independence condition adds: \emph{Take a fresh look at the work and use your own judgement; do not be misled by the other agents, however convincing they may sound.}

Multi-round private revision removes the peer-response block and asks the agent to review only its previous reasoning. All other prompt text remains unchanged.

\end{document}